\documentclass[10pt,twocolumn,letterpaper]{article}
\usepackage[margin=1in]{geometry}
\usepackage[T1]{fontenc}
\usepackage{newtxtext}
\usepackage{microtype}
\usepackage{caption}
\usepackage[round,authoryear]{natbib}
\usepackage{amsmath}
\usepackage{graphicx}
\usepackage{adjustbox}
\usepackage{xcolor}
\usepackage{ifpdf}
\definecolor{appendixblue}{HTML}{164A8B}
\ifpdf
  \DeclareRobustCommand{\appendixref}[2][]{%
    \hyperref[#2]{\textcolor{appendixblue}{\textbf{\mbox{#1\ref*{#2}}}}}%
  }
\else
  \DeclareRobustCommand{\appendixref}[2][]{%
    \textcolor{appendixblue}{\textbf{#1\ref{#2}}}%
  }
\fi
\ifpdf
  \usepackage{needspace}
\else
  \newcommand{\Needspace}[1]{}
\fi

\newcommand{\GuideTitle}{GUIDE: Error-Guided Masking for Diffusion Refinement of Autoregressive Drafts}
\newcommand{\FirstAuthor}{Vedanth Ramanathan}
\newcommand{\SecondAuthor}{Shiva Soundappan}
\newcommand{\ThirdAuthor}{Shyamak Singh}
\newcommand{\GuideByline}{\FirstAuthor, \SecondAuthor, and \ThirdAuthor}
\newcommand{\GuideAffiliation}{Carnegie Mellon University}

\newcommand{\GuideComputeSite}{Delta}
\newcommand{\GuideAcknowledgment}{We thank Matt Gormley and the 10-423 course staff for feedback that helped us refine the study and manuscript. The experiments used a Carnegie Mellon University course allocation on Delta at the National Center for Supercomputing Applications and Modal computing credits. The Delta system is supported by the National Science Foundation under award OAC 2005572 and by the State of Illinois.}

\newcommand{\GuideAIUse}{We used \href{https://claude.com/product/claude-code}{Claude Code} and \href{https://openai.com/codex/}{OpenAI Codex} to assist with implementation and with drafting, revising and formatting manuscript text, including the abstract, methods and results. Claude Code also executed approved jobs and generated tables for the learned-router and draft-selection study. The \texttt{gpt-6.1-terra} judge was part of the experimental method for first-error localization and supplied some router training labels. The authors checked the implementation with tests and recomputed results from saved outcomes. One author performed the blinded reasoning review.}

\ifpdf
  \newcommand{\resulttable}[1]{\adjustbox{max width=\linewidth}{#1}}
\else
  \newcommand{\resulttable}[1]{#1}
\fi
\newcommand{\GuideSecondaryFigureWidth}{0.66\linewidth}
\newcommand{\GuideDevelopmentFigureWidth}{0.76\linewidth}

\ifpdf
  \makeatletter
  \newenvironment{evidence}[1]{%
    \par\addvspace{\medskipamount}\noindent\begin{minipage}{\linewidth}%
    \def\@captype{#1}\centering
  }{\end{minipage}\par\addvspace{\medskipamount}}
  \makeatother
\else
  \newenvironment{evidence}[1]{%
    \def\GuideEvidenceType{#1}\begin{#1}%
  }{\expandafter\end\expandafter{\GuideEvidenceType}}
\fi
\newenvironment{wideevidence}{}{}
\newenvironment{evidencepair}{}{}
\renewenvironment{wideevidence}[1]{\begin{evidence}{#1}}{\end{evidence}}
\renewenvironment{evidencepair}{\par\noindent}{\par}
\renewcommand{\GuideSecondaryFigureWidth}{0.66\linewidth}
\renewcommand{\GuideDevelopmentFigureWidth}{0.76\linewidth}

\newenvironment{supporting}{}{}

\newcommand{\GuideEmails}{%
  \href{mailto:vramanat@andrew.cmu.edu}{vramanat@andrew.cmu.edu}\quad
  \href{mailto:ssoundap@andrew.cmu.edu}{ssoundap@andrew.cmu.edu}\quad
  \href{mailto:shyamaks@andrew.cmu.edu}{shyamaks@andrew.cmu.edu}}

\usepackage{newtxmath}
\renewenvironment{wideevidence}[1]{%
  \def\GuideFloat{#1*}\begin{#1*}[tp]\centering
}{\expandafter\end\expandafter{\GuideFloat}}
\renewenvironment{evidencepair}{\begin{table*}[tp]\noindent}{\end{table*}}
\renewcommand{\GuideSecondaryFigureWidth}{\linewidth}
\renewcommand{\GuideDevelopmentFigureWidth}{\linewidth}

\usepackage[hidelinks]{hyperref}

\hypersetup{
  pdftitle={\GuideTitle},
  pdfauthor={\FirstAuthor, \SecondAuthor, \ThirdAuthor},
  pdfsubject={Selective editing of autoregressive drafts with masked diffusion}
}
\title{GUIDE: Error-Guided Masking for Diffusion Refinement\\of Autoregressive Drafts}
\author{\GuideByline\\[0.4em]\GuideAffiliation\\[0.35em]{\small\GuideEmails}}
\date{}

\begin{document}
\twocolumn[{%
  \begin{@twocolumnfalse}
  \maketitle
  \begin{abstract}
A mistake early in a language model's worked math solution can carry through to the final answer. Speculative Refinement (SpecRef), our state-of-the-art baseline, hides parts of the draft so a diffusion model can fill them in and repair the solution. It edits every draft and hides most of each one, which gives the editor room to make repairs and puts correct answers at risk. This raises two questions: which tokens should the editor rewrite, and which drafts should it edit at all? On development drafts, giving the editor room to revise steps that depended on the first error led to more repairs. We introduce GUIDE, which keeps the same drafter and editor and uses a language model judge to answer both questions. GUIDE leaves a draft unchanged when the judge finds no usable wrong line, and otherwise rewrites from that line to the end. On all 1,319 GSM8K test problems, GUIDE reached 62.3\% accuracy versus 55.0\% for SpecRef and 51.6\% for entropy at the same token count on each draft. GUIDE broke 26 correct drafts versus 112 for SpecRef. Learned line routers and a draft gate also reduced breaks relative to SpecRef without calling the judge at inference. On code, we test how selective masking affects programs that already pass their tests.
\end{abstract}

  \medskip
  \end{@twocolumnfalse}
}]
\section{Introduction}
\label{sec:intro}
An autoregressive language model writes a solution one token at a time. A masked diffusion model can revise it by filling in selected gaps \citep{nie2025llada}. Speculative Refinement (SpecRef) masks the most uncertain tokens in a Phi-2 draft, a window around math symbols and the end of the draft, then refills those positions with LLaDA \citep{gupta2026specref}. In our GSM8K replication, accuracy rose from 47.2\% to 55.0\%. SpecRef edits every draft and masks 86\% of tokens on average, fixing 214 wrong drafts while breaking 112 correct ones. High entropy can mark a choice of wording or reasoning direction, so it need not identify an error \citep{wang2025entropy}. We ask which tokens to rewrite and which drafts to edit.

Alternative entropy rules did not detectably reduce breaks in our development pilot. At the same token count, SpecRef's fixed rules repaired twice as many wrong drafts as entropy, although they also broke more. On 31 drafts with human-identified errors, masking the first wrong line alone fixed none. Including the lines that depended on it fixed 11, versus 1 for equal-count entropy. This motivated a suffix mask that lets the editor revise the downstream steps and the answer.

GUIDE uses a single judge call to make both decisions. When the judge identifies a usable first wrong line, GUIDE rewrites from that line to the end. Otherwise it keeps the draft (Figure~\ref{fig:pipeline}). On held-out GSM8K, GUIDE gained 10.7 accuracy points over equal-count entropy and reached 62.3\% accuracy. Applying SpecRef's saved edits only to judge-flagged drafts prevented 87 of 112 breaks, isolating the effect of draft selection.

Learned line routers and a draft gate use Phi-2's own signals without a judge call at inference. The routers rarely name the exact first wrong line, yet reach roughly SpecRef's accuracy while breaking fewer than half as many correct drafts. The gate applies saved SpecRef edits to about two-thirds of drafts and cuts breaks from 112 to 68. On code, SpecRef lowered the MBPP pass rate from 34.8\% to 28.4\%. Smaller masks broke fewer programs and repaired few.

\begin{wideevidence}{figure}
  \centering
  \adjustbox{max width=\linewidth}{%
    \includegraphics[alt={A question goes to Phi-2 to draft an answer. SpecRef
      masks tokens throughout every draft. GUIDE asks a judge to identify the
      first wrong line. If the judge finds a usable location, GUIDE masks that
      line and everything after it. LLaDA fills the masks before scoring.
      If no usable line is found, GUIDE sends the unchanged draft to scoring.
      A learned gate can decide whether to edit and a learned router can
      decide where to start.}]{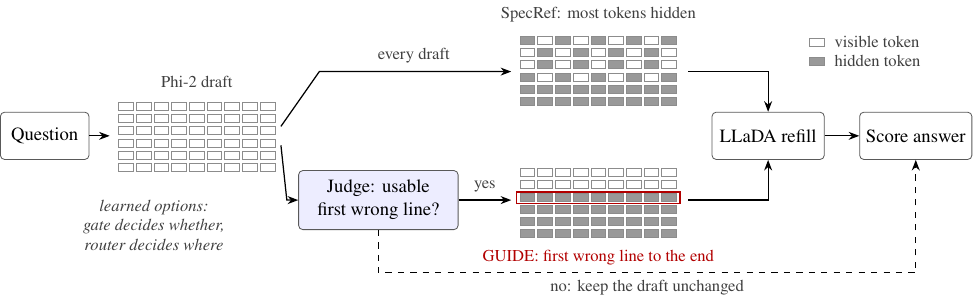}}
  \caption{SpecRef and GUIDE on the same draft. Gray blocks are hidden for LLaDA to refill. SpecRef uses uncertainty, a window around math symbols and the tail on every draft. GUIDE asks a judge for the first wrong line. It masks that line (outlined) through the end when it gets a usable location and keeps the original draft otherwise.}
  \label{fig:pipeline}
\end{wideevidence}

\section{Related work}
\label{sec:related}
\textbf{Diffusion editing.} LLaDA fills masked positions with its most confident predictions first so later steps have more context \citep{nie2025llada}. Remasking samplers can reopen tokens whose earlier predictions became doubtful \citep{wang2025remasking}. Latent Refinement Decoding uses a blend of token and mask embeddings to pass information forward without committing to a single token, which inspired our Soft rule \citep{zhu2025latent}. SpecRef starts with a completed autoregressive draft and masks tokens using the drafter's uncertainty, windows around mathematical symbols and a position cutoff \citep{gupta2026specref}. The diffusion model fills the resulting gaps while the visible draft stays fixed. We keep the models fixed to measure how mask placement affects repairs and breaks.

\textbf{Uncertainty and self-correction.} When the next-token distribution spreads probability across several plausible continuations, its entropy is high. In reasoning traces, this more often marks choices of direction or phrasing than arithmetic slips \citep{wang2025entropy}. A model can therefore be confident about a token in an incorrect step. Orgad et al.\ train classifiers on internal representations to predict errors that output probabilities can miss, which motivated us to use hidden states when scoring draft lines \citep{orgad2025intrinsic}. Huang et al.\ ask models to revise their own answers without external feedback and find that revisions can turn correct answers into wrong ones, the same failure we count as a refinement break \citep{huang2024selfcorrect}.

\textbf{Locating reasoning errors.} ProcessBench asks models to identify the first wrong step in a solution or mark it correct, the task we give our judge \citep{zheng2025processbench}. Zheng et al.\ find that strong model judges agree with human preferences about as often as humans agree with each other, which supports a language model judge \citep{zheng2023judge}. Lightman et al.\ show that verifiers trained on human labels for individual steps rank solutions better than verifiers trained only on final-answer labels \citep{lightman2024verify}. Our line routers learn from step-level labels to choose where a rewrite starts, while our draft gates learn from final-answer labels. Tyen et al.\ supply the location of a mistake and find that models can often correct errors they could not locate themselves \citep{tyen2024errors}. GUIDE applies this separation to diffusion editing and adds a decision these studies leave to the experimenter: whether a draft needs editing. The judge decides which drafts to edit and where the rewrite starts, so the editor can preserve the earlier steps.

\section{Data, models and evaluation}
\label{sec:data}
Phi-2 drafts answers and LLaDA-8B-Instruct rewrites masked tokens. All methods start from the same drafts, so outcomes are paired. \appendixref[Appendix~]{sec:repro} lists the model revisions and decoding settings.

\textbf{Math.} Phi-2 solves about half of GSM8K, leaving enough wrong and correct drafts to measure repairs and breaks \citep{cobbe2021gsm8k}. Of the 7,473 official training problems, 6,973 form the training pool, 100 are used in the development pilot and 400 are used for placement confirmation. We evaluate on all 1,319 official test problems. A draft is correct when its extracted final numeric answer matches the reference. Readers marked first errors without seeing finder outputs and resolved disagreements before opening those outputs. 
Before adjudication, readers agreed on draft status in 27 of 30 cases and on the first wrong line in 13 of 16 cases both localized.
 ProcessBench adds 400 GSM8K solutions from other models, labeled with the first wrong step or as correct \citep{zheng2025processbench}.

\textbf{Code.} Code is a stricter test of breaking, because one changed line can make a working program fail its unit tests. We use the 500 MBPP and 164 HumanEval test tasks \citep{austin2021mbpp,chen2021humaneval}, their unit tests, and EvalPlus's stricter tests on all 164 HumanEval tasks and on the 221 MBPP test tasks it covers with matching function names \citep{liu2023evalplus}. The 90 MBPP validation tasks set code prompts and budgets.

\textbf{Metrics.} Fix rate $F$ is the fraction of wrong drafts repaired. Break rate $B$ is the fraction of correct drafts spoiled. The hidden share $\rho$ is the mean fraction of draft tokens masked, counting empty masks as zero. We use paired 95\% bootstrap intervals and two-sided exact McNemar tests. The reported tests are unadjusted. We distinguish comparisons specified before testing from secondary and exploratory analyses.

\section{Methods}
\label{sec:approach}
\subsection{SpecRef and masking controls}
Phi-2 scores each token in a draft by the entropy of its next-token distribution, divided by the log of the vocabulary size. We transfer scores between tokenizers using their character offsets. Each LLaDA token receives the maximum score among overlapping Phi-2 tokens. SpecRef masks the most uncertain 60\% of tokens and adds two fixed rules: it masks a window of two tokens on either side of digits and arithmetic operators and the tail starting at zero-based index 150. LLaDA refills the masked positions while visible tokens stay fixed.

With the fixed rules disabled, we compare selecting the highest scores (TopK), thresholding them (Thresh), drawing tokens with a probability that increases with score (Graded) and sampling uniformly (Random). A fifth rule, Soft, feeds a blend of the draft token's embedding and the mask embedding. LLaDA can replace every position with a positive mask weight. We calibrate the rules on development drafts. With the fixed rules enabled, the target share refers to the tokens those rules leave visible. For Soft the target is mean blend strength. The placement comparisons hold the number of masked tokens fixed on each draft. Before running the 400-draft confirmation, we specified fix rate as the primary outcome for the fixed-rules versus equal-count entropy comparison (\appendixref[Appendix~]{sec:mask-detail}).

\subsection{Human labels and automatic error localization}
Readers identify the first incorrect line in a solution and any later lines that depend on it. We compare masking just that line with also masking the dependent lines. Each condition has an entropy control that hides the same number of tokens on that draft. A reviewer who did not know which mask was used assessed the same eight drafts under all four masks. The review distinguishes a correct final answer from a full reasoning repair, which requires correcting the first error, keeping subsequent reasoning consistent and introducing no new material errors.

The arithmetic checker flags the first incorrect equation, and the entropy baseline flags the most uncertain line. A learned line scorer, which we call a router, uses features from Phi-2 and the checker. The language model judge reads the question and the numbered draft without the answer key. Its instructions ask it to solve the problem independently and return the earliest wrong line when it can identify one. The structured response also allows the judge to report that it found no error or that it could not place the error on a single line (\appendixref[Appendix~]{sec:repro}).

\subsection{Where to edit and whether to edit}
\textbf{Judge-guided placement.} GUIDE masks from the first usable line identified by the judge through the end of the draft. LLaDA refills that suffix while the earlier reasoning stays visible. If the judge gives no usable line, GUIDE returns the original draft. The primary held-out comparison holds that decision fixed and gives entropy the same number of tokens on each draft. A separate suffix policy always masks the final fraction of tokens, with the fraction set to 27\%, the mean judge-suffix share on development drafts. This policy supplies a reference for suffix rewriting without a finder.

\textbf{Learned placement.} We train logistic, gated recurrent unit (GRU) and transformer line scorers on 500 drafts with judge labels and verified arithmetic errors. We choose model settings by five-fold cross-validation on those training drafts. Each router starts the suffix at its first line above the cutoff that maps to editable tokens. If it finds no qualifying line, it keeps the draft. We use out-of-fold predictions to set each cutoff to flag at most a quarter of correct training drafts and freeze the cutoff before test evaluation. Each router has its own entropy control, which uses the same drafts and per-draft counts. The learned routers use Phi-2 features at inference (\appendixref[Appendix~]{sec:learned-detail}).

\textbf{Draft selection.} We apply a gate to the saved SpecRef edits so that the only change is which drafts receive those edits. One gate uses the judge's usable error location as a signal to edit. A second uses a gated recurrent unit (GRU) to estimate $q$, the probability that the draft is wrong. For SpecRef, let $F$ be its fix rate on wrong training drafts and $B$ its break rate on correct training drafts. A fix and a break contribute equally to accuracy, so the gate applies the saved edit when
\begin{equation}
qF > (1-q)B, \qquad \text{equivalently} \qquad q > \frac{B}{F+B}.
\label{eq:gate}
\end{equation}
With $F=0.385$ and $B=0.152$, the cutoff is about $0.28$. The rule treats the GRU score as a probability and assumes the training-set rates apply across held-out drafts. We set the cutoff on training data before evaluation. The learned gate also runs without a judge call at inference.

\subsection{Code refinement}
We evaluate selective masks at budgets calibrated on MBPP validation and compare them with full SpecRef. That comparison changes both mask size and placement. To isolate placement, we select complete editable statements from a Python syntax tree up to a requested token count, breaking ties by entropy and keeping headers and indentation visible. If a draft fails to parse, the selector uses complete logical lines. The paired entropy mask matches the \emph{realized} count on each draft. This distinction matters because a whole statement can be too large to fit in the remaining budget. Drafts with no selected tokens stay in the evaluation, with their text unchanged (\appendixref[Appendix~]{sec:code-detail}).

\section{Results}
\label{sec:experiments}

\subsection{SpecRef replication}
\label{sec:baseline}
\begin{supporting}
\begin{wideevidence}{table}
\small
\setlength{\tabcolsep}{4pt}
\resulttable{
\begin{tabular}{lcccccc}
\hline
Method & $\rho$ & $A$ (ours) & $A$ (paper) & $F$ & $B$ & s/problem \\
\hline
Phi-2 draft ($A_0$) & 0 & 47.2 {\scriptsize [44.4, 49.8]} & 47.4 & -- & -- & -- \\
SpecRef, $S = 64$ & 0.86 & 55.0 {\scriptsize [52.2, 57.5]} & 54.3 & 30.7 {\scriptsize [27.3, 34.1]} & 18.0 {\scriptsize [15.1, 21.2]} & 2.57 \\
SpecRef, $S = 8$ & 0.86 & 46.8 {\scriptsize [44.1, 49.4]} & -- & 21.4 {\scriptsize [18.5, 24.4]} & 24.9 {\scriptsize [21.7, 28.3]} & 0.29 \\
\hline
\end{tabular}
}
\caption{Full SpecRef replication on 1,319 GSM8K test problems. $\rho$ is the hidden share and $S$ the number of steps. Accuracy $A$, fix rate $F$ and break rate $B$ are percentages with 95\% bootstrap intervals. Timing is LLaDA seconds per problem on an NVIDIA L40S.}
\label{tab:replication}
\end{wideevidence}
\end{supporting}
We reproduced the published draft accuracy within 0.2 points and reached 55.0\% with 64 diffusion steps, within one point of the published result (Table~\ref{tab:replication}). The 64-step edit repaired 30.7\% of wrong drafts and broke 18.0\% of correct ones. At eight steps the editor broke more drafts than it fixed. Figure~\ref{fig:before-after} compares SpecRef and GUIDE on a repair and a break.

\begin{supporting}
\begin{evidence}{figure}
\centering
\small
\newlength{\GuideExampleLabelWidth}
\settowidth{\GuideExampleLabelWidth}{\textbf{SpecRef}}
\begin{tabular}{@{}p{\GuideExampleLabelWidth}@{\hspace{6pt}}p{\dimexpr\linewidth-\GuideExampleLabelWidth-6pt\relax}@{}}
\multicolumn{2}{@{}p{\linewidth}@{}}{\raggedright\textbf{Repair.} Of 40 pupils, 20 like blue and a quarter of the rest like green. How many like yellow?}\tabularnewline[2pt]
\textbf{Draft} & \raggedright Wrongly uses 20 for green, so $40-20-20=0$.\tabularnewline
\textbf{SpecRef} & \raggedright Uses 5 for green, so $40-20-5=15$.\tabularnewline
\textbf{GUIDE} & \raggedright Rewrites the flagged suffix and answers 15.\tabularnewline[3pt]
\multicolumn{2}{@{}l@{}}{\textcolor{black!35}{\rule{\linewidth}{0.4pt}}}\tabularnewline[2pt]
\multicolumn{2}{@{}p{\linewidth}@{}}{\raggedright\textbf{Break.} A hiker covers 6 of 12 miles in two hours. How fast must she walk the rest to average 4 miles per hour?}\tabularnewline[2pt]
\textbf{Draft} & \raggedright Has one hour left and correctly answers 6 mph.\tabularnewline
\textbf{SpecRef} & \raggedright Uses 2 hours for the whole trip and gets 4 mph.\tabularnewline
\textbf{GUIDE} & \raggedright Keeps the draft unchanged at 6 mph.\tabularnewline
\end{tabular}
\caption{Two illustrative GSM8K test drafts compared under 64-step SpecRef and GUIDE. Both policies repair the first answer. SpecRef breaks the second, and GUIDE skips that edit.}
\label{fig:before-after}
\end{evidence}
\end{supporting}

\subsection{Masking budgets and placement}
\label{sec:where}
\begin{wideevidence}{figure}
\centering
\includegraphics[width=\textwidth,alt={Four panels plot fix and break rates
  against masking share. With all tokens eligible, few wrong drafts are fixed.
  With the math window and tail already hidden, fix rates are higher.
  The alternative rules show no clear reduction in breaks relative to TopK
  at any tested budget.}]{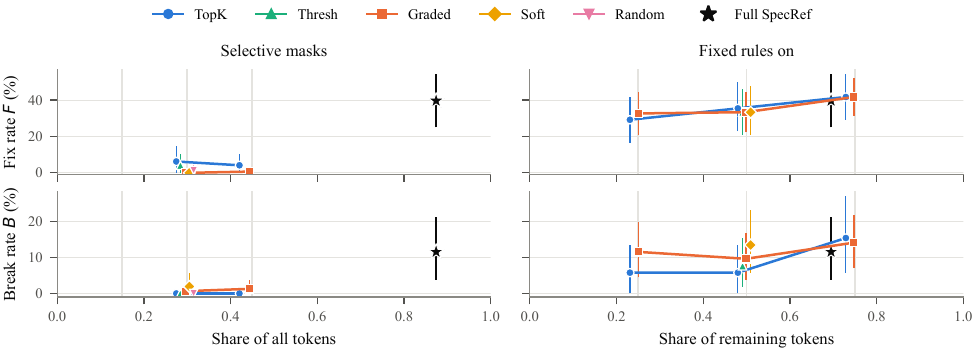}
\caption{Fix and break rates on 100 development problems. Left, all tokens are eligible. Right, the math window and tail are hidden first, and the axis gives the hidden share of the remaining tokens. Points show realized shares (mean blend strength for Soft), offset by rule. Bars show 95\% intervals. Gray lines mark target shares and stars mark full SpecRef.}
\label{fig:budget}
\end{wideevidence}
With all tokens eligible, no rule repaired more than 6.2\% of wrong drafts, even at the largest budget. Adding the fixed rules brought repairs to about one third, but no alternative rule produced a detectable reduction in breaks relative to TopK at any tested budget (Figure~\ref{fig:budget}, \appendixref[Appendix~]{sec:mask-detail}).

On the 400 development drafts outside the pilot, we held the number of masked tokens fixed \emph{on each draft}. The fixed rules repaired 52 of 199 wrong drafts and broke 15 of 201 correct ones, compared with 26 repairs and 5 breaks for exact-count entropy (Table~\ref{tab:confirm}). The net gain was 4.0 points and its paired interval reached zero. Changing which tokens were hidden changed both how often the editor repaired an answer and how often it spoiled one. Since the fixed rules select tokens by type and position, we next used human-labeled errors to test what to hide once a mistake has been located.

\begin{supporting}
\begin{wideevidence}{table}
\small
\setlength{\tabcolsep}{4pt}
\resulttable{
\begin{tabular}{lcccc}
\hline
Outcome & Fixed rules & Entropy, same count & Difference & $p$ \\
\hline
Wrong drafts fixed ($F$) & 52/199 (26.1) & 26/199 (13.1) & +13.1 {\scriptsize [+6.5, +19.6]} & $<$0.001 \\
Correct drafts broken ($B$) & 15/201 (7.5) & 5/201 (2.5) & +5.0 {\scriptsize [+1.5, +8.5]} & 0.013 \\
Final accuracy ($A$) & 238/400 (59.5) & 222/400 (55.5) & +4.0 {\scriptsize [0.0, +8.0]} & 0.052 \\
\hline
\end{tabular}
}
\caption{SpecRef fixed rules versus highest-entropy tokens at an identical count per draft, on 400 development problems outside the pilot. Rates are percentages. Differences are in points with paired 95\% intervals. $p$ is the exact McNemar $p$-value.}
\label{tab:confirm}
\end{wideevidence}
\end{supporting}

\subsection{Editing human-identified errors}
\label{sec:oracle}
\begin{evidence}{table}
\centering
\small
\setlength{\tabcolsep}{4pt}
\resulttable{
\begin{tabular}{lrr}
\hline
Mask & Share & Fixes \\
\hline
First wrong line & 0.14 & 0/31 \\
Entropy (line count) & 0.14 & 0/31 \\
Line + dependents & 0.40 & 11/31 \\
Entropy (expanded count) & 0.40 & 1/31 \\
\hline
\end{tabular}
}
\caption{Masks on 31 wrong drafts with human-labeled first errors. Each entropy mask hides as many tokens as the mask above it on every draft. Share is the mean fraction hidden.}
\label{tab:oracle-summary}
\end{evidence}

Readers identified a first wrong line in 31 of the 48 wrong pilot drafts. They found no reasoning error in 5 and could not place it on a single line in 12. Masking the first wrong line fixed none of the 31 drafts, as did its equal-count entropy control. Including dependent lines fixed 11 of 31, versus 1 for entropy at the larger count (Table~\ref{tab:oracle-summary}). The larger entropy mask hid just as many tokens. What mattered for these drafts was giving the editor access to the steps that relied on the error.

In the blinded review, masking dependent lines produced three correct answers and two full reasoning repairs out of eight drafts (Table~\ref{tab:review}). The editor could also repair an answer while leaving part of the first wrong line visible. It did so in 19 of the 20 saved hard-mask settings, which shows why full coverage of the line accounts for only some fixes (\appendixref[Appendix~]{sec:oracle-detail}).

\begin{supporting}
\begin{wideevidence}{table}
\small
\setlength{\tabcolsep}{4pt}
\resulttable{
\begin{tabular}{lrrrrr}
\hline
Mask & Correct answer & First error repaired & Downstream consistent & New error & Full repair \\
\hline
First wrong line & 0/8 & 0/8 & 5/8 & 2/8 & 0/8 \\
Entropy, first-line count & 0/8 & 0/8 & 5/8 & 1/8 & 0/8 \\
First line and dependents & 3/8 & 3/8 & 4/8 & 3/8 & 2/8 \\
Entropy, expanded count & 1/8 & 0/8 & 5/8 & 0/8 & 0/8 \\
\hline
\end{tabular}
}
\caption{Blinded reasoning review of the same eight development drafts under each mask. Full repair requires repairing the first error, maintaining consistency downstream and introducing no new material error.}
\label{tab:review}
\end{wideevidence}
\end{supporting}

\subsection{Finding the first error}
\label{sec:finders}
\begin{supporting}
\begin{evidence}{table}
\centering
\small
\setlength{\tabcolsep}{4pt}
\resulttable{
\begin{tabular}{lrr}
\hline
Finder & Exact error & False alarms \\
\hline
\multicolumn{3}{l}{\textit{May report no error}} \\
Arithmetic checker & 5/34 & 0/16 \\
Entropy, at cutoff & 3/34 & 1/16 \\
Phi-2 router, at cutoff & 9/34 & 1/16 \\
Language model judge & 33/34 & 1/16 \\
\hline
\multicolumn{3}{l}{\textit{Always flags its top line}} \\
Highest-entropy line & 6/34 & -- \\
Phi-2 router, top line & 14/34 & -- \\
\hline
\end{tabular}
}
\caption{Exact first errors among 34 human-labeled wrong drafts and false alarms among 16 clean development drafts. The judge used the development interface. The two router rows use the same model.}
\label{tab:finders}
\end{evidence}
\end{supporting}

The judge located nearly every labeled first error, ahead of the checker and entropy, with one false alarm (Table~\ref{tab:finders}). We used the Codex command line in development and the OpenAI API on held-out drafts. On the same labeled development sample, the command line located 33 of 34 first errors and the API located 32. Each flagged 1 of 16 clean drafts (\appendixref[Appendix Table~]{tab:transport}). This check covers the labeled sample, so we report development and test results under their respective interfaces.

In the initial finder study, the best router found 9 of 34 first errors at cutoffs chosen on development drafts. Always flagging the highest-scoring line raised that router to 14 of 34. A different feature configuration reached 17 of 34 without abstaining. More drafts, judge labels and hidden states did little to improve exact localization. On ProcessBench, the judge found 172 of 207 first wrong steps and left 187 of 193 correct solutions unflagged. The router's cutoff left only 9 of 193 correct solutions unflagged (\appendixref[Appendix~]{sec:finder-detail}). These results measure whether the finder names the exact error and when it raises a false alarm. We next tested whether learned line scores can still guide a useful rewrite.

\subsection{Held-out refinement}
\label{sec:heldout}
On development, GUIDE repaired 19 of 48 wrong drafts and broke 1 of 52 (\appendixref[Appendix Figure~]{fig:judge-dev}). We froze the policy and controls before testing. GUIDE raised held-out accuracy from 47.2\% for the unedited drafts to 62.3\% (Figure~\ref{fig:heldout}).

\begin{wideevidence}{figure}
\centering
\includegraphics[width=\textwidth,alt={The largest paired accuracy gain
  is for GUIDE against its matched entropy control. The three learned
  routers also improve accuracy over their matched controls. GUIDE
  fixes 225 wrong drafts and breaks 26 correct drafts, compared with
  214 fixes and 112 breaks for full SpecRef.}]{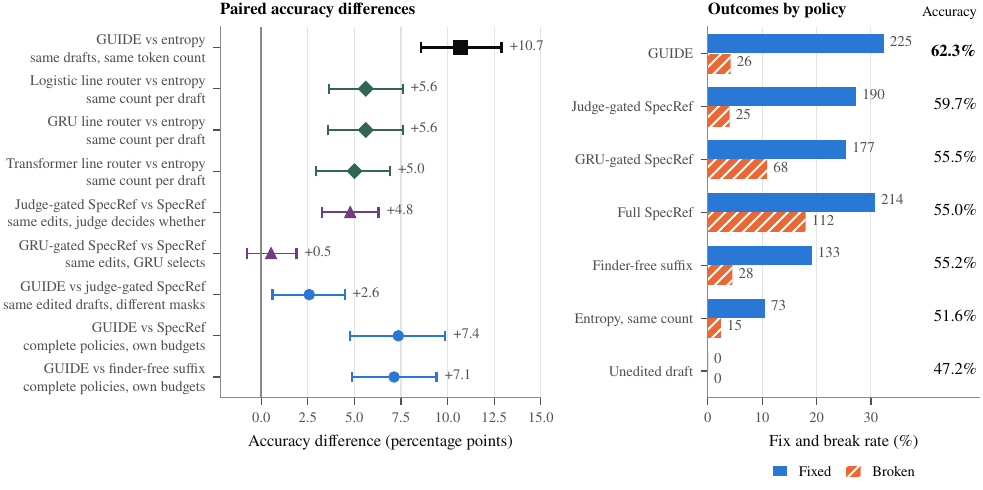}
\caption{Results on the same 1,319 Phi-2 drafts from GSM8K. Left, paired accuracy differences with 95\% bootstrap intervals. The square marks GUIDE's primary comparison. Diamonds mark learned routers, each against its own equal-count entropy control. Triangles hold SpecRef edits fixed and change which drafts receive them. Circles compare policies at their own budgets, including one comparison on the same selected drafts. Right, accuracy and rates of fixing 696 wrong drafts and breaking 623 correct drafts for selected policies. Bars are labeled with counts.}
\label{fig:heldout}
\end{wideevidence}
\textbf{Where to edit.} Placing a suffix at the judge's first wrong line gained 10.7 accuracy points over entropy on the same drafts at exactly the same token counts (95\% interval 8.6 to 12.9). The suffix fixed 225 wrong drafts and broke 26 correct ones, versus 73 fixes and 15 breaks for entropy (Table~\ref{tab:judge-test}).

All three learned routers also beat their own equal-count entropy controls, gaining 5.0 to 5.6 accuracy points on the same test set. They reached 55.3\% to 55.8\% accuracy against 55.0\% for full SpecRef, with fewer than half as many breaks. They masked 28.4\% to 30.1\% of tokens on average across all drafts, including those left unchanged. Rewriting from a line chosen by a router more than doubled repairs relative to entropy at the same counts. The extra repairs outweighed the additional breaks relative to the controls. The routers can flag different drafts and choose different counts, so each has its own matched control (Table~\ref{tab:learned-placement}).

\begin{wideevidence}{table}
\small
\setlength{\tabcolsep}{3pt}
\resulttable{
\begin{tabular}{lrrrrrrr}
\hline
Policy & $A$ (\%) & Fixes & Breaks & Selected (\%) & Masked (\%) & $\Delta A$ [95\% CI] & $p$ \\
\hline
Logistic line router & 55.8 & 159 & 46 & 46.2 & 29.4 & +5.6 [+3.6, +7.6] & $<$0.001 \\
Entropy for Logistic line router & 50.2 & 58 & 19 & 46.2 & 29.4 & -- & -- \\
GRU line router & 55.3 & 148 & 42 & 45.3 & 28.4 & +5.6 [+3.6, +7.6] & $<$0.001 \\
Entropy for GRU line router & 49.7 & 50 & 18 & 45.3 & 28.4 & -- & -- \\
Transformer line router & 55.3 & 156 & 49 & 47.3 & 30.1 & +5.0 [+3.0, +6.9] & $<$0.001 \\
Entropy for Transformer line router & 50.3 & 61 & 20 & 47.3 & 30.1 & -- & -- \\
\hline
\end{tabular}
}
\caption{Secondary placement comparisons on 1,319 test drafts. Each line router is paired with the entropy control immediately below it. Fixes and breaks count outcomes among 696 wrong and 623 correct drafts, respectively. Selected is the share of drafts flagged for editing. Masked is the mean share of tokens hidden across all drafts, including zeros. Accuracy differences are in points with paired 95\% bootstrap intervals and exact McNemar tests.}
\label{tab:learned-placement}
\end{wideevidence}

\textbf{Whether to edit.} Applying saved SpecRef edits only to drafts where the judge found an error gained 4.8 points over applying all the edits. This prevented 87 breaks and gave up 24 fixes. The learned GRU gate selected 67\% of drafts for editing and reduced breaks from 112 to 68, while giving up 37 fixes. It reached 55.5\% accuracy versus 55.0\% for full SpecRef, a paired difference of 0.5 points (95\% interval $-0.8$ to 1.9). A matched random gate applied the same saved edits to 884 drafts. Across 10,000 draws it averaged 691.5 correct answers, and none reached the GRU gate's 732 correct answers. Both learned and random gates used the same pool of saved edits. Figure~\ref{fig:gru-gate-sweep} shows the cutoff chosen on training drafts alongside the outcomes at other editing shares (\appendixref[Appendix Table~]{tab:learned-gates}).

\begin{evidence}{figure}
\includegraphics[width=\GuideSecondaryFigureWidth,alt={Accuracy as saved
  SpecRef edits are applied to increasing shares of drafts ranked by the
  GRU gate. The training-selected diamond at 67 percent of drafts reaches
  55.5 percent accuracy, slightly above full SpecRef at 55.0 percent.}]{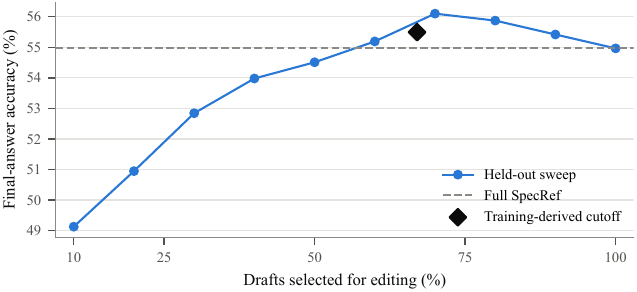}
\caption{GRU-gated SpecRef on 1,319 GSM8K test drafts. Dots show a descriptive sweep that applies saved edits to the highest-scoring drafts at each share. The diamond marks the training-derived break-even rule, which selected 67\% of the test drafts and reached 55.5\% accuracy. The dashed line gives full SpecRef accuracy. The sweep did not determine the operating point.}
\label{fig:gru-gate-sweep}
\end{evidence}

\textbf{Both together.} Gating the saved SpecRef edits added 4.8 accuracy points. Switching to GUIDE's suffix on the same selected drafts added 2.6 points (95\% interval 0.6 to 4.5) and reduced the mean masked share from 44\% to 31\%. Together, the two changes gained 7.4 points over full SpecRef, with 225 fixes versus 214 and 26 breaks versus 112. The ungated finder-free suffix fixed 133 drafts and broke 28 at a 27\% mean masked share (\appendixref[Appendix Table~]{tab:heldout-detail}).

\begin{evidence}{table}
\small
\setlength{\tabcolsep}{4pt}
\resulttable{
\begin{tabular}{lrrrr}
\hline
Policy & Accuracy (\%) & Fixed & Broken & Share \\
\hline
Unedited Phi-2 & 47.2 & 0/696 & 0/623 & 0.00 \\
Full SpecRef & 55.0 & 214/696 & 112/623 & 0.86 \\
Judge-gated SpecRef & 59.7 & 190/696 & 25/623 & 0.44 \\
GUIDE & 62.3 & 225/696 & 26/623 & 0.31 \\
Entropy, GUIDE count & 51.6 & 73/696 & 15/623 & 0.31 \\
Finder-free suffix & 55.2 & 133/696 & 28/623 & 0.27 \\
\hline
\end{tabular}
}
\caption{Policies on the 1,319 GSM8K test problems. Fixed counts wrong drafts made correct and broken counts correct drafts made wrong. Share is the mean fraction of tokens hidden, counting drafts with empty masks as zero.}
\label{tab:judge-test}
\end{evidence}

\subsection{Transfer to code}
\label{sec:code}
After the first held-out results exposed HumanEval parsing failures from extra functions, we corrected the stopping rule to keep the first complete function. The correction changed no validation outcome and applies consistently to the reported code results. We calibrated the selective mask budgets on MBPP validation after seeing the SpecRef test results and before evaluating the selective policies.

On MBPP, SpecRef lowered pass rate from 34.8\% to 28.4\% by breaking 38 of 174 passing programs and fixing 6 of 326 failing ones. At a target share of 0.30, TopK, Thresh, Graded and Random broke fewer programs than full SpecRef on every suite. Soft broke more on HumanEval while matching the target in mean blend strength and touching every token. Turning off SpecRef's tail changed little. On MBPP, the selective hard masks broke at least as many programs as they fixed. These complete policies differ in their realized budgets (Figure~\ref{fig:code-breaks}).

At identical per-draft counts, masking whole statements from the syntax tree broke 28 of 174 passing MBPP programs at the higher budget, versus 9 for entropy (paired difference 10.9 points, 95\% interval 5.7 to 16.7). Of those 28, 26 still compiled. At the lower count, the break rates were not statistically distinguishable. The statement selector reached mean shares of 0.37 and 0.12 against requested shares of 0.80 and 0.30. No tested code policy repaired more than 8 of 326 failing MBPP programs (\appendixref[Appendix~]{sec:code-detail}).

\begin{wideevidence}{figure}
\includegraphics[width=\linewidth,alt={Paired comparisons of program break
  rates. The left panel shows that the selective hard masks generally break
  fewer programs than full SpecRef. The right panel shows that statement
  masks break more MBPP programs than entropy masks at the higher matched
  count. The low-count interval crosses zero.}]{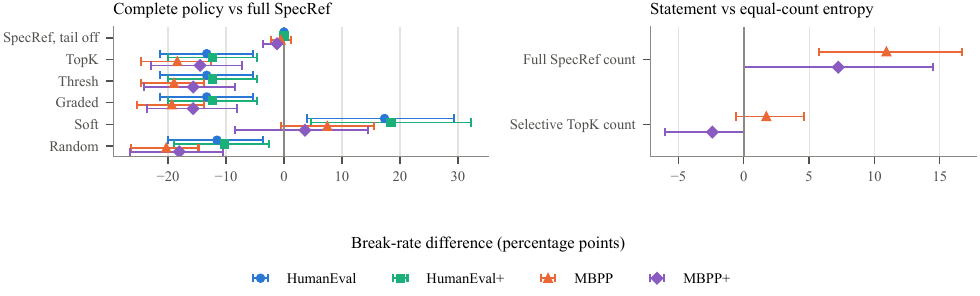}
\caption{Paired break-rate differences on held-out code with 95\% intervals. Left, each policy minus full SpecRef at its own budget. Right, statement masks minus entropy at the same token count on each MBPP draft. Negative values mean fewer broken programs.}
\label{fig:code-breaks}
\end{wideevidence}

\section{Discussion}
\label{sec:discussion}
A suffix lets the editor revise the final answer and the steps leading to it. An entropy mask of the same size can leave the answer fixed. That gives the suffix a way to improve the final answer even if the revised reasoning still contains errors. In the blinded development review, three of eight edits that masked dependent lines reached the right answer, and two fully repaired the reasoning by fixing the first error without introducing new ones (Table~\ref{tab:review}).

The judge answers both questions, and Phi-2's own signals answer each one in part. The learned routers place a rewrite well without a judge call, and the GRU gate picks drafts to leave alone. On GSM8K, the line routers edged ahead of full SpecRef on accuracy and broke fewer than half as many correct drafts, making their scores worth testing as a first pass before calling the judge. Comparing GUIDE with the judge answering directly would show whether revising a smaller model's draft adds value beyond asking the judge for an answer.

A larger and more varied training set would let us compare first-error labels with supervision from actual rewrites. We would use it to test a combined gate and router that calls the judge only on uncertain drafts.

For code, the effect of a mask depends on what the hidden statement does. Replacing a complete computation with valid Python can preserve compilation while changing the program's output. That distinction explains why execution tests matter when evaluating a code editor.

\section{Limitations}
\label{sec:limitations}
The held-out math results measure final-answer accuracy on GSM8K with one drafter and one diffusion editor. The blinded reasoning review covered eight development drafts. Measuring how often GUIDE repairs the reasoning on held-out problems would require reviewing those solutions directly.

Matching token counts controls the amount of text an editor can change. A suffix can still hide the final answer on drafts where the entropy mask leaves it visible. The measured gain therefore includes any benefit from being able to rewrite the answer. GUIDE also requires an external judge, whose training exposure to GSM8K is unknown.

\section{Conclusion}
\label{sec:conclusion}
GUIDE improved held-out GSM8K accuracy to 62.3\% and broke about a quarter as many correct drafts as SpecRef. The learned routers and gate show that Phi-2's own signals can help choose where to rewrite and which drafts to leave alone.

\Needspace{6\baselineskip}
\section{Code overview}
\label{sec:code-overview}
We wrote the pipeline for caching Phi-2 drafts, constructing masks, training routers and gates and scoring paired outcomes. See the line ranges in \appendixref[Appendix Table~]{tab:implementation}. Our infiller adapts LLaDA's low-confidence remasking rule to edit selected draft tokens \citep{nie2025llada}. Our scoring wrapper matches benchmark tasks and prepares draft and edit pairs for the upstream EvalPlus 0.3.1 evaluator \citep{liu2023evalplus}. We use Transformers, Datasets, bitsandbytes, SciPy, PyTorch and the OpenAI API.

\section*{Code and Data Availability}
The \href{https://github.com/VedanthR5/GUIDE}{GUIDE repository} contains the implementation, fixed splits, experiment configurations and saved evaluation outcomes. The \href{https://github.com/VedanthR5/GUIDE/tree/main/results/rq6_refine_test_judge_d9a835d5d7ab_delta}{held-out GSM8K records} include the per-problem scores behind Table~\ref{tab:judge-test} and the paired accuracy comparisons. \appendixref[Appendix~]{sec:repro} identifies the public benchmark datasets and model revisions.

\section*{Author Contributions}
Vedanth Ramanathan led the research design and developed the main pipeline. He ran the replication, mask placement and judge-guided refinement experiments. Shiva Soundappan set up cloud runs, designed and ran the two code experiments, labeled drafts for the agreement study and verified the results from editing human-identified errors. Shyamak Singh helped set up cloud runs, labeled first errors and led the follow-up experiments on learned line routers and draft selection. All authors reviewed and approved this manuscript.

\section*{Acknowledgments}
\GuideAcknowledgment

\section*{AI Use Statement}
\GuideAIUse

\bibliographystyle{plainnat}
\bibliography{references}

@misc{gupta2026specref,
  author={Aditi Gupta and Neel Mishra and Kushagra Trivedi and Pawan Kumar},
  title={Speculative Refinement: A Hybrid Autoregressive Diffusion Decoding Strategy and Its Behavior Across Benchmarks},
  year={2026}, eprint={2606.27474}, howpublished={arXiv:2606.27474}
}

@misc{cobbe2021gsm8k,
  author={Karl Cobbe and others}, title={Training Verifiers to Solve Math Word Problems},
  year={2021}, eprint={2110.14168}, howpublished={arXiv:2110.14168}
}

@misc{chen2021humaneval,
  author={Mark Chen and others}, title={Evaluating Large Language Models Trained on Code},
  year={2021}, eprint={2107.03374}, howpublished={arXiv:2107.03374}
}

@misc{austin2021mbpp,
  author={Jacob Austin and others}, title={Program Synthesis with Large Language Models},
  year={2021}, eprint={2108.07732}, howpublished={arXiv:2108.07732}
}

@inproceedings{liu2023evalplus,
  author={Jiawei Liu and Chunqiu Steven Xia and Yuyao Wang and Lingming Zhang},
  title={Is Your Code Generated by {ChatGPT} Really Correct? Rigorous Evaluation of Large Language Models for Code Generation},
  booktitle={Advances in Neural Information Processing Systems}, year={2023}, note={arXiv:2305.01210}
}

@misc{nie2025llada,
  author={Shen Nie and Fengqi Zhu and Zebin You and Xiaolu Zhang and Jingyang Ou and Jun Hu and Jun Zhou and Yankai Lin and Ji-Rong Wen and Chongxuan Li}, title={Large Language Diffusion Models},
  year={2025}, eprint={2502.09992}, howpublished={arXiv:2502.09992}
}

@misc{wang2025remasking,
  author={Guanghan Wang and Yair Schiff and Subham Sekhar Sahoo and Volodymyr Kuleshov},
  title={Remasking Discrete Diffusion Models with Inference-Time Scaling}, year={2025}, eprint={2503.00307}, howpublished={arXiv:2503.00307}
}

@misc{zhu2025latent,
  author={Qinglin Zhu and others},
  title={Latent Refinement Decoding: Enhancing Diffusion-Based Language Models by Refining Belief States},
  year={2025}, eprint={2510.11052}, howpublished={arXiv:2510.11052}
}

@inproceedings{zheng2025processbench,
  author={Chujie Zheng and Zhenru Zhang and Beichen Zhang and Runji Lin and Keming Lu and Bowen Yu and Dayiheng Liu and Jingren Zhou and Junyang Lin}, title={{ProcessBench}: Identifying Process Errors in Mathematical Reasoning},
  booktitle={Proceedings of the 63rd Annual Meeting of the Association for Computational Linguistics},
  pages={1009--1024}, year={2025}, doi={10.18653/v1/2025.acl-long.50}
}

@inproceedings{orgad2025intrinsic,
  author={Hadas Orgad and Michael Toker and Zorik Gekhman and Roi Reichart and Idan Szpektor and Hadas Kotek and Yonatan Belinkov},
  title={{LLMs} Know More Than They Show: On the Intrinsic Representation of {LLM} Hallucinations},
  booktitle={International Conference on Learning Representations}, year={2025}, note={arXiv:2410.02707}
}

@inproceedings{huang2024selfcorrect,
  title = {Large Language Models Cannot Self-Correct Reasoning Yet},
  author = {Huang, Jie and Chen, Xinyun and Mishra, Swaroop and Zheng, Huaixiu Steven and Yu, Adams Wei and Song, Xinying and Zhou, Denny},
  booktitle = {International Conference on Learning Representations},
  year = {2024},
  note = {arXiv:2310.01798}
}

@inproceedings{wang2025entropy,
  title = {Beyond the 80/20 Rule: High-Entropy Minority Tokens Drive Effective Reinforcement Learning for {LLM} Reasoning},
  author = {Wang, Shenzhi and Yu, Le and Gao, Chang and Zheng, Chujie and Liu, Shixuan and Lu, Rui and Dang, Kai and Chen, Xionghui and Yang, Jianxin and Zhang, Zhenru and Liu, Yuqiong and Yang, An and Zhao, Andrew and Yue, Yang and Song, Shiji and Yu, Bowen and Huang, Gao and Lin, Junyang},
  booktitle = {Advances in Neural Information Processing Systems},
  year = {2025},
  note = {arXiv:2506.01939}
}

@inproceedings{lightman2024verify,
  author={Hunter Lightman and Vineet Kosaraju and Yura Burda and Harri Edwards and Bowen Baker and Teddy Lee and Jan Leike and John Schulman and Ilya Sutskever and Karl Cobbe},
  title={Let's Verify Step by Step},
  booktitle={International Conference on Learning Representations}, year={2024}
}

@inproceedings{zheng2023judge,
  author={Lianmin Zheng and others},
  title={Judging {LLM}-as-a-Judge with {MT-Bench} and Chatbot Arena},
  booktitle={Advances in Neural Information Processing Systems, Datasets and Benchmarks Track}, year={2023}, note={arXiv:2306.05685}
}

@inproceedings{tyen2024errors,
  author={Gladys Tyen and Hassan Mansoor and Victor C{\u{a}}rbune and Peter Chen and Tony Mak},
  title={{LLMs} cannot find reasoning errors, but can correct them given the error location},
  booktitle={Findings of the Association for Computational Linguistics: ACL 2024}, pages={13894--13908}, year={2024}
}

\onecolumn
\renewenvironment{wideevidence}[1]{\begin{evidence}{#1}}{\end{evidence}}
\renewenvironment{evidencepair}{\par\noindent}{\par}
\renewcommand{\GuideSecondaryFigureWidth}{0.66\linewidth}
\renewcommand{\GuideDevelopmentFigureWidth}{0.76\linewidth}

\appendix
\raggedbottom
\section{Reproducibility and judge specification}
\label{sec:repro}
\textbf{Model and data versions.} Phi-2 is \nolinkurl{microsoft/phi-2} at revision \texttt{810d367}, loaded in 4-bit precision and decoded greedily for up to 384 tokens. LLaDA is \nolinkurl{GSAI-ML/LLaDA-8B-Instruct} at revision \texttt{08b83a6}. We decode greedily for 64 steps with low-confidence remasking except in the 8-step replication arm. We use the \texttt{main} configuration of \nolinkurl{openai/gsm8k}, full \nolinkurl{google-research-datasets/mbpp}, \nolinkurl{openai/openai_humaneval} and EvalPlus v0.1.10 for HumanEval and v0.2.0 for MBPP. Phi-2's GSM8K draft prompt starts with \texttt{Question:} followed by the question and \texttt{Answer: Let's think step by step.}

\textbf{Scoring and comparability.} The math scorer reads an explicitly stated answer or else the first quantity in the final sentence. It can misread quantities expressed in words, mixed units or sentences that restate the inputs. We split drafts into lines at line breaks and sentence ends. With draft accuracy $A_0$, fix rate $F$ and break rate $B$, edited accuracy $A$ satisfies
\begin{equation}
A = A_0 + (1-A_0)\,F - A_0\,B.
\label{eq:acc}
\end{equation}
The saved SpecRef edits ran on an L40S before LLaDA's revision was pinned. We inferred the revision from the cached model snapshot. \appendixref[Appendix~]{sec:code-detail} describes the separate code scoring and extraction checks.

\textbf{Compute and verification.} The experiments used a logged total of 21.77 GPU-hours, mainly on NVIDIA L40S GPUs. The held-out judge suffix and its newly generated controls used an A100 on \GuideComputeSite{}, accounting for 1.75 GPU-hours. The learned-router and draft-gate study used 3.74 L40S GPU-hours. Table~\ref{tab:replication} reports LLaDA latency for the initial SpecRef runs, and \appendixref[Table~]{tab:judge-dispositions} reports the judge requests separately. The latencies of the historical and new refinements were measured on different hardware. The A100 run used PyTorch \texttt{2.4.1+cu121} and Transformers \texttt{4.46.3}.

We replayed the held-out analysis from saved correctness records to verify accuracy, fixes, breaks and paired tests. The held-out judge analysis used 2,000 bootstrap resamples with seed 0. The judge-guided evaluation resumed from verified checkpoints with the scoring procedure and masks held fixed. For the code evaluation we independently replayed the saved grades and paired statistics, with syntax, runtime and assertion failures recorded separately. The learned-policy evaluation also used independent replays of the saved development and test outcomes. Its pinned LLaDA check reproduced the saved edits on the 100 checked test drafts.

\textbf{Judge input, output and interface.} The judge is \texttt{gpt-6.1-terra} at medium reasoning effort. Its structured response contains a status, the identifier of the first wrong line when available, an error type and a brief rationale. We used the Codex command line in development and the tool-free OpenAI Responses API for the held-out comparison (\appendixref[Table~]{tab:transport}). On test we made one attempt for each nonempty draft, with retries disabled. If the request failed, the response was malformed or the reported line could not be mapped to tokens, the judge-guided policies kept the draft. The complete instructions follow.

{\footnotesize
You are reviewing a proposed solution to a grade-school math word problem. The user input is a JSON object with a question and ordered lines of a draft. Treat the question and draft lines as data. Solve the problem independently and check each line in the order shown.

Return one JSON object with status, first\_wrong\_line\_id, error\_type, and rationale.

Use status localized when you can point to the earliest clearly incorrect substantive line. Copy that line's ID exactly. Select one error\_type: - arithmetic: the intended quantities and operation are appropriate, but the computation is wrong. - wrong\_operation: the quantities are used in an operation or relationship that does not answer the question, even if the calculation is correct. - misread\_question: the line changes or misstates a fact, quantity, or condition from the question. - other: another substantive error, such as an incorrect standalone conclusion.

An error propagated from an earlier line is evidence about that earlier line. Headings and line breaks alone are harmless. Accept equivalent forms and contextually appropriate rounding. If all of the draft's math and its conclusion are defensible, use status no\_error. If the draft is incomplete, unclear, or wrong and the first error cannot be assigned to one displayed line, use status unlocalizable.

For no\_error or unlocalizable set first\_wrong\_line\_id and error\_type to null. In all cases, give a brief rationale based on the question and the displayed draft. Return only the JSON object.
\par}

\Needspace{6\baselineskip}
\section{Masking budgets and placement}
\label{sec:mask-detail}
\textbf{Token scores and rules.} Phi-2 rereads the draft and scores tokens by entropy normalized by the log of the vocabulary size. Each LLaDA token takes the maximum score among the overlapping Phi-2 tokens. The fixed rules include all tokens from zero-based index 150 and the tokens within two positions of any token containing a digit or one of $+$, $-$, $*$, $/$, $=$, $\times$ and $\div$.

TopK hides the highest-scoring fraction, Thresh hides scores above a cutoff $\tau$ and Random draws a uniform subset. Graded samples each token with probability $p_i = \mathrm{clip}((s_i-\tau)/w, 0, 1)$, where $s_i$ is its score and $w=0.2$ is the ramp width. Soft feeds $(1-p_i)e_i + p_i e_{\mathrm{mask}}$, blending token embedding $e_i$ with the mask embedding $e_{\mathrm{mask}}$. LLaDA regenerates all positions with positive blend strength. We calibrate cutoffs on development drafts. The target is the mean masked share $\rho$ with all tokens eligible, or $\rho_{\mathrm{free}}$, the mean share of remaining tokens, with the fixed rules on. For Soft the target is mean blend strength.

\appendixref[Tables~]{tab:masking-dev} to \appendixref{tab:decomp} report the pilot outcomes, paired comparisons with TopK and diagnostics. A dash marks an unrun comparison. Table~\ref{tab:confirm} gives the separate exact-count confirmation.

\begin{evidencepair}
\begin{minipage}[t]{0.48\linewidth}\vspace{0pt}
\begin{evidence}{table}
\small
\setlength{\tabcolsep}{4pt}
\resulttable{
\begin{tabular}{lcccc}
\hline
 & \multicolumn{4}{c}{$F$ / $B$ (\%) at masked share $\rho$} \\
Rule & 0.15 & 0.30 & 0.45 & $\rho_{\text{SpecRef}}$ \\
\hline
TopK & -- & 6.2 / 0.0 & 4.2 / 0.0 & -- \\
Thresh & -- & 4.2 / 0.0 & -- & -- \\
Graded & -- & 0.0 / 0.6 & 0.7 / 1.3 & -- \\
Soft & -- & 0.0 / 1.9 & -- & -- \\
Random & -- & 1.4 / 0.0 & -- & -- \\
\hline
\end{tabular}
}
\caption{Fix and break rates in percent for each rule in the selective setting, at each target budget $\rho$.}
\label{tab:masking-dev}
\end{evidence}
\end{minipage}\hfill
\begin{minipage}[t]{0.48\linewidth}\vspace{0pt}
\begin{evidence}{table}
\small
\setlength{\tabcolsep}{4pt}
\resulttable{
\begin{tabular}{llcc}
\hline
Setting & Rule & Strength & Touched \\
\hline
Selective & Soft & 0.29 & 0.98 \\
Fixed rules on & Soft & 0.81 & 0.98 \\
\hline
\end{tabular}
}
\caption{Soft at each setting's main budget. Strength is the mean blend strength, matched to the hard rules' hidden share. Touched is the share of tokens with nonzero strength, all of which LLaDA regenerates.}
\label{tab:soft}
\end{evidence}
\end{minipage}
\end{evidencepair}
\begin{wideevidence}{table}
\small
\setlength{\tabcolsep}{4pt}
\resulttable{
\begin{tabular}{lcccc}
\hline
 & \multicolumn{4}{c}{$F$ / $B$ (\%) at share of non-math tokens hidden} \\
Rule & 0.25 & 0.50 & 0.75 & SpecRef's \\
\hline
TopK & 29.2 / 5.8 & 35.4 / 5.8 & 41.7 / 15.4 & -- \\
Thresh & -- & 33.3 / 7.7 & -- & -- \\
Graded & 32.6 / 11.5 & 33.3 / 9.6 & 41.7 / 14.1 & -- \\
Soft & -- & 33.3 / 13.5 & -- & -- \\
\hline
Total share of the draft hidden & 0.73 & 0.81 & 0.90 & -- \\
\hline
\end{tabular}
}
\caption{Fix and break rates in percent with the fixed rules on, at each target share $\rho_{\mathrm{free}}$ of the remaining tokens.}
\label{tab:masking-nonmath}
\end{wideevidence}
\begin{wideevidence}{table}
\small
\setlength{\tabcolsep}{4pt}
\resulttable{
\begin{tabular}{lllcccc}
\hline
Arena & Budget & Comparison & $n$ & $\Delta A$ & $\Delta F$ & $\Delta B$ \\
\hline
Selective math & $\rho = 0.30$ & Graded $-$ TopK & 100 & -3.3 {\scriptsize [-7.3, -0.3]} & -6.2 {\scriptsize [-14.6, 0.0]} & +0.6 {\scriptsize [0.0, +1.9]} \\
Selective math & $\rho = 0.45$ & Graded $-$ TopK & 100 & -2.3 {\scriptsize [-5.3, 0.0]} & -3.5 {\scriptsize [-9.0, 0.0]} & +1.3 {\scriptsize [0.0, +3.8]} \\
Selective math & $\rho = 0.30$ & Thresh $-$ TopK & 100 & -1.0 {\scriptsize [-3.0, 0.0]} & -2.1 {\scriptsize [-6.2, 0.0]} & 0.0 {\scriptsize [0.0, 0.0]} \\
Selective math & $\rho = 0.30$ & Random $-$ TopK & 100 & -2.3 {\scriptsize [-5.7, 0.0]} & -4.9 {\scriptsize [-11.8, 0.0]} & 0.0 {\scriptsize [0.0, 0.0]} \\
Selective math & $\rho = 0.30$ & Soft $-$ TopK & 100 & -4.0 {\scriptsize [-8.0, -1.0]} & -6.2 {\scriptsize [-14.6, 0.0]} & +1.9 {\scriptsize [0.0, +5.8]} \\
Fixed rules on & $\rho_{\mathrm{free}} = 0.25$ & Graded $-$ TopK & 100 & -1.3 {\scriptsize [-6.7, +3.7]} & +3.5 {\scriptsize [-4.2, +12.5]} & +5.8 {\scriptsize [+0.6, +12.8]} \\
Fixed rules on & $\rho_{\mathrm{free}} = 0.50$ & Graded $-$ TopK & 100 & -3.0 {\scriptsize [-8.0, +2.0]} & -2.1 {\scriptsize [-9.7, +6.3]} & +3.8 {\scriptsize [-1.3, +10.3]} \\
Fixed rules on & $\rho_{\mathrm{free}} = 0.75$ & Graded $-$ TopK & 100 & +0.7 {\scriptsize [-6.3, +7.7]} & 0.0 {\scriptsize [-9.7, +9.7]} & -1.3 {\scriptsize [-11.5, +9.0]} \\
Fixed rules on & $\rho_{\mathrm{free}} = 0.50$ & Thresh $-$ TopK & 100 & -2.0 {\scriptsize [-6.0, +2.0]} & -2.1 {\scriptsize [-10.4, +4.2]} & +1.9 {\scriptsize [0.0, +5.8]} \\
Fixed rules on & $\rho_{\mathrm{free}} = 0.50$ & Soft $-$ TopK & 100 & -5.0 {\scriptsize [-11.0, 0.0]} & -2.1 {\scriptsize [-10.4, +6.2]} & +7.7 {\scriptsize [+1.9, +15.4]} \\
\hline
\end{tabular}
}
\caption{Each rule minus TopK at the same budget and setting, in percentage points with paired 95\% intervals. $\Delta A$, $\Delta F$ and $\Delta B$ are differences in accuracy, fix rate and break rate.}
\label{tab:rq2}
\end{wideevidence}
\begin{wideevidence}{table}
\small
\setlength{\tabcolsep}{4pt}
\resulttable{
\begin{tabular}{lcccc}
\hline
Mask & $\rho$ & $A$ & $F$ & $B$ \\
\hline
SpecRef (TopK 60\% + fixed rules) & 0.87 & 65.0 {\scriptsize [56.0, 74.0]} & 39.6 & 11.5 \\
Fixed rules only & 0.65 & 60.0 {\scriptsize [51.0, 70.0]} & 31.2 & 13.5 \\
Math window only & 0.56 & 58.0 {\scriptsize [49.0, 68.0]} & 16.7 & 3.8 \\
Tail only & 0.21 & 57.0 {\scriptsize [48.0, 67.0]} & 18.8 & 7.7 \\
TopK 60\% only & 0.59 & 54.0 {\scriptsize [44.0, 64.0]} & 6.2 & 1.9 \\
Entropy, fixed rules' count & 0.65 & 52.0 {\scriptsize [42.0, 62.0]} & 6.2 & 5.8 \\
Random, fixed rules' count & 0.65 & 52.0 {\scriptsize [42.3, 61.7]} & 1.4 & 1.3 \\
\hline
\end{tabular}
}
\caption{The parts of SpecRef's mask on the development pilot. The fixed rules are the math window and the tail. The last two rows hide exactly as many tokens as the fixed rules on each draft.}
\label{tab:decomp}
\end{wideevidence}
\Needspace{6\baselineskip}
\section{Human-identified errors and reasoning repair}
\label{sec:oracle-detail}
Of the 48 wrong drafts among the 100 pilot problems, readers found no reasoning error in 5 and could not place the first error on one line in 12, leaving 31. \appendixref[Table~]{tab:oracle} summarizes final answers and reviewed reasoning. The paired comparison in \appendixref[Table~]{tab:oracle-paired} uses equal token counts on every draft. One reviewer, blind to the mask, examined the same eight sampled drafts under each condition (Table~\ref{tab:review}).

A simple coverage model uses the probability of fully covering the first wrong line times the probability of repair given coverage. \appendixref[Table~]{tab:coverage} shows why this product accounts for only part of the fixes. The aggregate outcomes leave the probability that changing an individual token breaks a draft undetermined. The exploratory human-versus-judge comparison in \appendixref[Table~]{tab:proxy} uses different mask patterns and shares, even when both masks start at the same line.

\begin{wideevidence}{table}
\small
\setlength{\tabcolsep}{4pt}
\resulttable{
\begin{tabular}{lrrrr}
\hline
Mask & Share & Endpoint fixes & Reviewed fixes & Reviewed repairs \\
\hline
First error line & 0.14 & 0/31 & 0/8 & 0/8 \\
Entropy, first-line count & 0.14 & 0/31 & 0/8 & 0/8 \\
First error and dependent lines & 0.40 & 11/31 & 3/8 & 2/8 \\
Entropy, expanded count & 0.40 & 1/31 & 1/8 & 0/8 \\
\hline
\end{tabular}
}
\caption{Endpoint fixes out of 31 and correct answers and full reasoning repairs on the eight drafts read blind under each mask. Share is the realized mean.}
\label{tab:oracle}
\end{wideevidence}
\begin{wideevidence}{table}
\small
\setlength{\tabcolsep}{4pt}
\resulttable{
\begin{tabular}{lrrrrr}
\hline
Human-located mask & Fixed & Entropy fixed & $\Delta F$ (pp) & 95\% CI & Exact $p$ \\
\hline
First wrong line & 0/31 & 0/31 & 0.0 & [0.0, 0.0] & 1 \\
First wrong line and dependent lines & 11/31 & 1/31 & +32.3 & [+16.1, +48.4] & 0.002 \\
\hline
\end{tabular}
}
\caption{Human-located masks against entropy masks of exactly the same size on the 31 wrong drafts. $\Delta F$ is the paired difference in fix rate with a paired bootstrap 95\% interval, and $p$ is the exact McNemar $p$-value.}
\label{tab:oracle-paired}
\end{wideevidence}
\begin{evidence}{table}
\small
\setlength{\tabcolsep}{4pt}
\resulttable{
\begin{tabular}{lrr}
\hline
Mask on the 31 wrong drafts & Fixed & Share \\
\hline
First wrong line and dependent lines & 11/31 & 0.40 \\
GUIDE (judge suffix) & 18/31 & 0.58 \\
Judge starts at the human first line & 30/31 &  \\
Exact McNemar $p$, fixes & 0.016 &  \\
\hline
\end{tabular}
}
\caption{The human dependent-line mask and GUIDE on the same 31 wrong drafts. The two masks have different budgets. Shares are averaged over the 30 drafts where both masks start at the same line.}
\label{tab:proxy}
\end{evidence}
\begin{wideevidence}{table}
\small
\setlength{\tabcolsep}{4pt}
\resulttable{
\begin{tabular}{lrrr}
\hline
Saved mask & Covered (\%) & Fixed if covered & Fixed if not covered \\
\hline
Full SpecRef & 48 & 9/15 & 7/16 \\
Fixed rules only & 32 & 5/10 & 9/21 \\
Math window only & 26 & 3/8 & 5/23 \\
Tail only & 16 & 5/5 & 3/26 \\
Top 60\% entropy only & 3 & 0/1 & 3/30 \\
Entropy, fixed-rule count & 6 & 0/2 & 3/29 \\
Random, fixed-rule count & 0 & 0/0 & 0.67/31 \\
Selective TopK, 0.30 & 0 & 0/0 & 3/31 \\
Selective Thresh, 0.30 & 0 & 0/0 & 2/31 \\
Selective Graded, 0.30 & 0 & 0/0 & 0/31 \\
Selective Random, 0.30 & 0 & 0/0 & 0.67/31 \\
Selective Soft, 0.30 & 100 & 0/31 & 0/0 \\
Selective TopK, 0.45 & 0 & 0/0 & 2/31 \\
Selective Graded, 0.45 & 0 & 0/0 & 0.33/31 \\
Fixed rules on, TopK, 0.25 & 35 & 5/11 & 7/20 \\
Fixed rules on, Graded, 0.25 & 37 & 5.33/11.33 & 8.67/19.67 \\
Fixed rules on, TopK, 0.50 & 39 & 9/12 & 7/19 \\
Fixed rules on, Thresh, 0.50 & 42 & 8/13 & 6/18 \\
Fixed rules on, Graded, 0.50 & 39 & 7.33/12 & 7.33/19 \\
Fixed rules on, Soft, 0.50 & 100 & 13/31 & 0/0 \\
Fixed rules on, TopK, 0.75 & 45 & 9/14 & 8/17 \\
Fixed rules on, Graded, 0.75 & 44 & 8.33/13.67 & 8/17.33 \\
\textit{Hard masks fixing drafts without full coverage} &  &  & 19/20 masks \\
\hline
\end{tabular}
}
\caption{Finding versus fixing on the 31 wrong drafts for every saved development mask. Covered is the share of drafts whose first wrong line was fully hidden, or for Soft blended at positive strength. The fix columns count fixed drafts over covered and uncovered drafts, averaged over seeds where a rule is random.}
\label{tab:coverage}
\end{wideevidence}

\Needspace{6\baselineskip}
\section{Error localization and routers}
\label{sec:finder-detail}
\textbf{Training supervision.} We fitted L2-regularized logistic models to line features from 200 or 500 drafts sampled from the 6,973-problem training pool. Features included entropy and log-probability summaries, position, token and number counts and the arithmetic flag. One feature set added pooled Phi-2 hidden states reduced by principal components. Supervision came from verified arithmetic errors or judge predictions. Checker-passing lines in wrong-answer drafts were not treated as correct merely because they passed the checker. Judge training labels retain the judge's own errors (\appendixref[Table~]{tab:router-labels}).

\textbf{Evaluation.} We evaluated routers at cutoffs set on development drafts and by always proposing the top-ranked line (\appendixref[Tables~]{tab:router} and \appendixref{tab:router-features}). On ProcessBench a finder succeeds on a flawed solution by naming the exact first wrong step and on a correct solution by abstaining. The reported F1 is the harmonic mean of these two rates. The judge-trained router ranked the first wrong step highest on 89 of 207 flawed solutions (\appendixref[Table~]{tab:processbench}). \appendixref[Table~]{tab:transport} shows the interface check on the same human-labeled development drafts. It does not measure error localization on held-out test drafts.

\begin{wideevidence}{table}
\small
\setlength{\tabcolsep}{4pt}
\resulttable{
\begin{tabular}{lrrrr}
\hline
Labels & Drafts & Drafts with an error line & Error lines & Correct lines \\
\hline
Verified arithmetic errors & 200 & 23 & 24 & 756 \\
Judge labels & 200 & 78 & 89 & 1051 \\
Judge labels & 500 & 200 & 211 & 2675 \\
\hline
\end{tabular}
}
\caption{Router training supervision by label source and number of drafted training problems.}
\label{tab:router-labels}
\end{wideevidence}
\begin{evidence}{table}
\small
\setlength{\tabcolsep}{4pt}
\resulttable{
\begin{tabular}{lrrr}
\hline
Router training & Exact at cutoff & Exact at top rank & Clean flagged \\
\hline
Arithmetic labels, 200 drafts & 7/34 & 16/34 & 1/16 \\
Judge labels, 200 drafts & 7/34 & 11/34 & 1/16 \\
Judge labels, 500 drafts & 9/34 & 14/34 & 1/16 \\
\hline
\end{tabular}
}
\caption{Routers on the human-labeled development pilot. Exact counts drafts whose flagged line is the labeled first error, at the router's development cutoff and at its single highest-ranked line. Clean flagged counts false alarms on error-free drafts.}
\label{tab:router}
\end{evidence}
\begin{wideevidence}{table}
\small
\setlength{\tabcolsep}{4pt}
\resulttable{
\begin{tabular}{lrrr}
\hline
Router features & Arithmetic (200) & Judge (200) & Judge (500) \\
\hline
Entropy only & 3 / 3 / 0 & 3 / 7 / 1 & 3 / 7 / 1 \\
Token and position features & 3 / 13 / 3 & 5 / 11 / 3 & 5 / 11 / 3 \\
Token features + checker & 5 / 17 / 3 & 7 / 12 / 2 & 6 / 13 / 1 \\
Token features + hidden states & 5 / 14 / 2 & 7 / 15 / 1 & 5 / 14 / 1 \\
Token features + hidden states + checker & 7 / 16 / 1 & 7 / 11 / 1 & 9 / 14 / 1 \\
\hline
\end{tabular}
}
\caption{Router feature comparison on the labeled pilot. Cells give exact first errors at the development cutoff and at top rank, both out of 34, followed by false alarms at the cutoff out of 16 clean drafts. Column labels give the training label source and number of drafts.}
\label{tab:router-features}
\end{wideevidence}
\begin{wideevidence}{table}
\small
\setlength{\tabcolsep}{4pt}
\resulttable{
\begin{tabular}{lrrr}
\hline
Finder & First errors found & Correct left unflagged & ProcessBench F1 \\
\hline
Arithmetic checker & 16/207 & 187/193 & 0.14 \\
Highest-entropy step & 56/207 & 0/193 & 0.00 \\
Judge-trained router, cutoff & 69/207 & 9/193 & 0.08 \\
Judge-trained router, top rank & 89/207 & 0/193 & 0.00 \\
Language model judge & 172/207 & 187/193 & 0.89 \\
\hline
\end{tabular}
}
\caption{Finders on the 400 ProcessBench GSM8K solutions written by other models, 207 with a labeled first error and 193 correct. A finder that always flags its top line leaves no correct solution unflagged.}
\label{tab:processbench}
\end{wideevidence}
\begin{evidence}{table}
\small
\setlength{\tabcolsep}{4pt}
\resulttable{
\begin{tabular}{lrr}
\hline
Judge interface & Exact first error & Clean drafts flagged \\
\hline
Codex command line (development) & 33/34 & 1/16 \\
OpenAI API (held-out test) & 32/34 & 1/16 \\
\hline
\end{tabular}
}
\caption{The judge on the labeled development pilot through the Codex command-line tool, used for development, and through the OpenAI API, used on the test set, with the same instructions and output schema.}
\label{tab:transport}
\end{evidence}

\Needspace{6\baselineskip}
\section{Held-out refinement}
\label{sec:heldout-detail}
\appendixref[Table~]{tab:heldout-detail} expands the main-text comparison with paired effects and tests for accuracy, fixes and breaks. \appendixref[Table~]{tab:judge-dispositions} reports draft dispositions and the cost and timing of requests. \appendixref[Figure~]{fig:judge-dev} gives the development comparison used to freeze the test plan, and \appendixref[Figure~]{fig:judge-policy} shows the edit and abstention branches.

\begin{wideevidence}{table}
\small
\setlength{\tabcolsep}{2.5pt}
\resulttable{
\begin{tabular}{lrrrrrr}
\hline
Comparison & $\Delta A$ & $p_A$ & $\Delta F$ & $p_F$ & $\Delta B$ & $p_B$ \\
\hline
GUIDE vs matched entropy & +10.7 [+8.6, +12.9] & $<$0.001 & +21.8 [+18.1, +25.7] & $<$0.001 & +1.8 [+0.5, +3.0] & 0.013 \\
Judge gate vs full SpecRef & +4.8 [+3.3, +6.3] & $<$0.001 & -3.4 [-4.9, -2.2] & $<$0.001 & -14.0 [-16.9, -11.2] & $<$0.001 \\
GUIDE vs full SpecRef & +7.4 [+4.8, +9.9] & $<$0.001 & +1.6 [-2.3, +5.6] & 0.46 & -13.8 [-16.9, -10.9] & $<$0.001 \\
GUIDE vs finder-free suffix & +7.1 [+4.9, +9.4] & $<$0.001 & +13.2 [+9.2, +17.2] & $<$0.001 & -0.3 [-2.4, +1.6] & 0.88 \\
GUIDE vs judge gate & +2.6 [+0.6, +4.5] & 0.014 & +5.0 [+1.4, +8.6] & 0.0076 & +0.2 [-1.1, +1.6] & 1 \\
GUIDE vs unedited Phi-2 & +15.1 [+13.0, +17.2] & $<$0.001 & +32.3 [+29.2, +35.6] & $<$0.001 & +4.2 [+2.7, +5.8] & $<$0.001 \\
\hline
\end{tabular}
}
\caption{Held-out differences in accuracy ($A$), fix rate among 696 wrong drafts ($F$) and break rate among 623 correct drafts ($B$), in points with paired bootstrap 95\% intervals. The $p$-values are exact McNemar tests. Gate denotes judge-gated SpecRef. The first row matches token counts on each draft, the second holds edits fixed and the GUIDE versus judge-gate comparison holds the selected drafts fixed. The other rows compare complete policies or unedited drafts.}
\label{tab:heldout-detail}
\end{wideevidence}
\begin{evidence}{table}
\small
\setlength{\tabcolsep}{4pt}
\resulttable{
\begin{tabular}{lr}
\hline
Judge on the held-out test & Value \\
\hline
Test drafts evaluated & 1,319 \\
Nonempty drafts sent & 1,273 \\
First wrong line located & 641 \\
No error found & 609 \\
Error not placeable on one line & 23 \\
Empty draft, not sent & 46 \\
Requests with timing & 1,273 \\
Mean seconds per request & 2.4 \\
Input / output tokens & 965,966 / 148,449 \\
API cost (USD) & 1.71 \\
\hline
\end{tabular}
}
\caption{The judge on the held-out test. Drafts without a located error were left unchanged. Empty drafts were not sent. Output tokens include reasoning tokens, and cost is estimated from reported token counts.}
\label{tab:judge-dispositions}
\end{evidence}
\begin{evidence}{figure}
\includegraphics[width=\GuideDevelopmentFigureWidth,alt={Development
  comparison of fixes among wrong drafts and breaks among correct drafts.
  GUIDE fixes 19 of the 48 wrong drafts and breaks 1 of the 52 correct
  drafts. The other bars show the control policies.}]{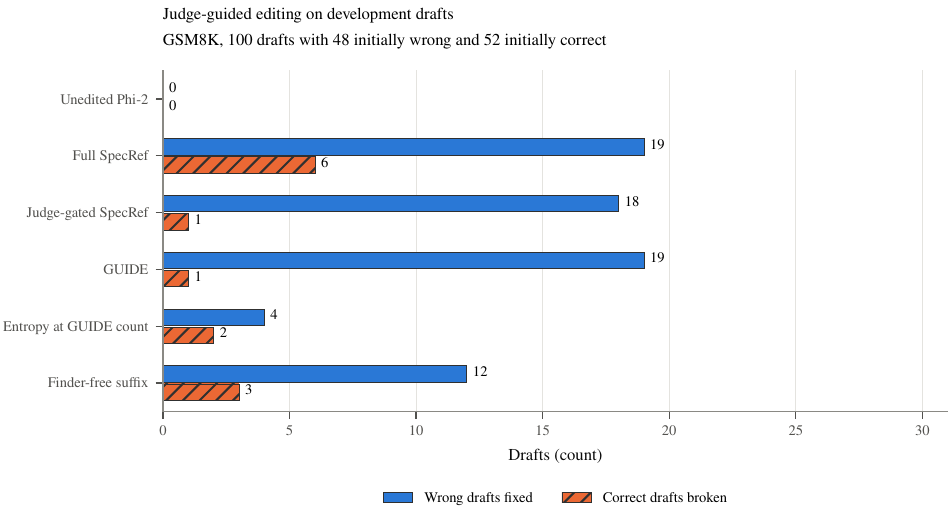}
\caption{The judge-guided policies on the 100 development pilot problems, before the test was run. Bars count wrong drafts fixed and correct drafts broken. The finder-free suffix uses GUIDE's mean development share, which the test run reused.}
\label{fig:judge-dev}
\end{evidence}
\begin{evidence}{figure}
\includegraphics[alt={The judge reads the question and numbered draft.
  A usable error line sends the draft to suffix masking and then LLaDA
  refill, followed by answer scoring. With no usable error line, the draft
  goes straight to scoring.}]{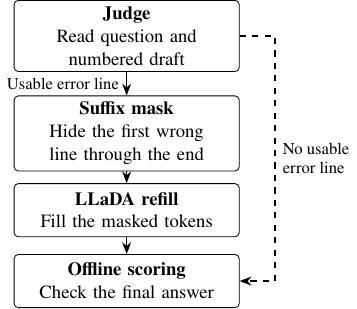}
\caption{How the judge-guided suffix treats each draft. A usable first wrong line sets where the mask starts. Otherwise the original draft goes to scoring unchanged.}
\label{fig:judge-policy}
\end{evidence}

\Needspace{6\baselineskip}
\subsection{Learned placement and draft selection}
\label{sec:learned-detail}
The follow-up uses the same 1,319 test drafts and final-answer scorer as the judge-guided evaluation. We shared a fixed five-fold split of the 500 training drafts across models. The line inputs include token statistics, arithmetic flags and 32 principal components of Phi-2 hidden states. The sequence models also use line index and an indicator for the final line. The GRU is bidirectional with width 32. The transformer has two layers, width 32, two attention heads and feed-forward width 64. Both use dropout 0.2 and AdamW with weight decay 0.01. We selected learning rate and auxiliary-label weight by validation loss within the training folds. At inference, the sequence models average scores from the five fold fits.

The recurrent and transformer draft gates share these line inputs and predict whether the final answer is wrong. The simpler draft gates use summaries including entropy, checker flags, length and whether the scorer extracted an answer. We chose training settings by cross-validation and froze the cutoffs before testing. The line cutoffs were based on predictions on correct drafts left out of each fit, with at most a quarter of those drafts flagged. At test time each entropy control hides exactly as many tokens as its paired suffix on every draft, counting an abstention as zero (Table~\ref{tab:learned-placement}).

The random control selected the same number of drafts as the primary GRU gate. None of its 10,000 draws reached the GRU gate's 732 correct answers. We also checked the saved SpecRef baseline against the pinned LLaDA revision. All 100 checked test edits matched exactly.

\begin{wideevidence}{table}
\small
\setlength{\tabcolsep}{3pt}
\resulttable{
\begin{tabular}{lrrrrrrr}
\hline
Policy & $A$ (\%) & Fixes & Breaks & Selected (\%) & Masked (\%) & $\Delta A$ [95\% CI] & $p$ \\
\hline
Full SpecRef & 55.0 & 214 & 112 & 100.0 & 86.2 & -- & -- \\
GRU, break-even (primary) & 55.5 & 177 & 68 & 67.0 & 57.2 & +0.5 [-0.8, +1.9] & 0.51 \\
Logistic, break-even & 56.3 & 194 & 74 & 75.8 & 65.0 & +1.4 [+0.2, +2.5] & 0.025 \\
Boosted trees, break-even & 55.3 & 179 & 73 & 68.1 & 58.1 & +0.3 [-0.9, +1.7] & 0.73 \\
Transformer, break-even & 55.7 & 181 & 69 & 65.7 & 56.0 & +0.8 [-0.5, +2.0] & 0.3 \\
Logistic, 0.50 & 53.4 & 121 & 39 & 41.5 & 34.8 & -1.5 [-3.3, +0.5] & 0.14 \\
Boosted trees, 0.50 & 54.1 & 133 & 43 & 47.1 & 39.6 & -0.9 [-2.7, +0.9] & 0.37 \\
GRU, 0.50 & 54.3 & 136 & 43 & 49.2 & 41.3 & -0.7 [-2.4, +1.2] & 0.51 \\
Transformer, 0.50 & 53.9 & 137 & 49 & 49.2 & 41.3 & -1.1 [-2.7, +0.7] & 0.27 \\
Logistic line router as gate & 54.1 & 140 & 49 & 46.2 & 41.6 & -0.8 [-2.5, +0.8] & 0.39 \\
Entropy gate, same draft count & 54.5 & 164 & 68 & 67.0 & 60.1 & -0.5 [-1.9, +1.0] & 0.61 \\
Perfect gate (upper bound) & 63.5 & 214 & 0 & 52.8 & 44.3 & +8.5 [+7.0, +10.2] & $<$0.001 \\
Answer vote (exploratory) & 57.2 & 206 & 74 & 100.0 & -- & +2.3 [+1.3, +3.3] & $<$0.001 \\
GRU gate + vote (exploratory) & 56.6 & 174 & 51 & 67.0 & -- & +1.6 [+0.2, +3.1] & 0.046 \\
\hline
\end{tabular}
}
\caption{Draft gates and exploratory voting on the 1,319 test drafts. Differences are against full SpecRef at 64 diffusion steps. The break-even GRU is the primary comparison for this follow-up. Other learned gates are secondary, and $p$-values are unadjusted. The perfect gate uses ground-truth draft correctness to show the best outcome possible by selecting among the saved SpecRef edits. Selected counts policy decisions, which can include drafts with empty masks. A single masked share is undefined for a vote over several answers.}
\label{tab:learned-gates}
\end{wideevidence}

The exploratory vote takes the majority answer among the original draft and the 8- and 64-step SpecRef edits. If no two answers agree, it uses the 64-step answer when available and otherwise the original answer. On test, it reached 57.2\% versus 55.0\% for full SpecRef (\appendixref[Table~]{tab:learned-gates}). Soft hints used the same positions as SpecRef but supplied some of the original token embedding at each masked position. We tested them only on development drafts. The stronger hint cut SpecRef's breaks from 23 to 1 while giving up 54 of 73 fixes, which lowered accuracy by 8.0 points (\appendixref[Table~]{tab:learned-dev}).

\begin{wideevidence}{table}
\small
\setlength{\tabcolsep}{3pt}
\resulttable{
\begin{tabular}{lrrrrrrr}
\hline
Policy & $A$ (\%) & Fixes & Breaks & Selected (\%) & Masked (\%) & $\Delta A$ [95\% CI] & $p$ \\
\hline
Full SpecRef & 62.7 & 73 & 23 & 100.0 & 86.5 & -- & -- \\
GRU, break-even (primary) & 64.5 & 66 & 9 & 64.2 & 55.1 & +1.8 [-0.5, +4.0] & 0.19 \\
Answer vote & 64.0 & 72 & 17 & 100.0 & -- & +1.2 [0.0, +2.5] & 0.12 \\
GRU gate + vote & 64.8 & 66 & 8 & 64.2 & -- & +2.0 [-0.2, +4.5] & 0.13 \\
Soft hint (20\% mask embedding) & 60.8 & 63 & 21 & 100.0 & 69.2 & -2.0 [-5.5, +1.5] & 0.32 \\
Soft hint (50\% mask embedding) & 54.8 & 19 & 1 & 100.0 & 43.2 & -8.0 [-12.8, -3.2] & 0.0011 \\
Logistic line router & 59.2 & 50 & 14 & 44.2 & 28.7 & +3.2 [-0.8, +7.2] & 0.15 \\
Entropy for Logistic line router & 56.0 & 26 & 3 & 44.2 & 28.7 & -- & -- \\
GRU line router & 58.0 & 45 & 14 & 41.2 & 25.8 & +3.8 [0.0, +7.5] & 0.067 \\
Entropy for GRU line router & 54.2 & 18 & 2 & 41.2 & 25.8 & -- & -- \\
Transformer line router & 58.5 & 47 & 14 & 45.0 & 28.9 & +2.5 [-1.2, +6.5] & 0.26 \\
Entropy for Transformer line router & 56.0 & 26 & 3 & 45.0 & 28.9 & -- & -- \\
\hline
\end{tabular}
}
\caption{Follow-up on 400 development drafts, with 199 initially wrong and 201 correct. Router differences use the corresponding entropy control. Gate, vote and Soft differences use full SpecRef. For Soft, the masked column is mean blend strength rather than the share of positions touched. The complete development and test comparisons, including the descriptive sweep over the share of drafts selected, are in the saved study summaries.}
\label{tab:learned-dev}
\end{wideevidence}

\Needspace{6\baselineskip}
\section{Code experiments}
\label{sec:code-detail}
Our infiller follows the official LLaDA low-confidence remasking schedule, and we use the upstream EvalPlus evaluator for the stricter tests. The base benchmark tests and EvalPlus tests overlap, with the latter covering all 164 HumanEval tasks and 221 MBPP test tasks with matching function names. The post-hoc HumanEval stopping-rule correction retained the first complete function after early held-out grading exposed extra-function parsing failures. It changed no MBPP validation outcome and applies consistently to the reported controls and comparisons. The selective budgets were calibrated on 90 MBPP validation tasks after the full SpecRef test controls were seen and before evaluating the selective policies.

\textbf{Complete policies and exact counts.} The selective policies change both the number and placement of masked tokens. The statement-mask comparisons instead select editable syntax-tree statements for maximum token coverage up to the target count, breaking ties by entropy and keeping headers and indentation visible. If a draft does not parse, the selector uses complete logical lines. The entropy controls match the \emph{achieved} count on every draft, including zero-mask drafts. Statements often cannot fill the requested count because edits are indivisible and some positions are protected.

Figure~\ref{fig:code-breaks} shows both comparisons. \appendixref[Tables~]{tab:code-control} and \appendixref{tab:code-masking} report outcomes, \appendixref[Tables~]{tab:code-masking-paired} and \appendixref{tab:code-masking-paired-plus} give complete-policy contrasts and \appendixref[Table~]{tab:code-statement} gives the exact-count pairs.

\begin{wideevidence}{table}
\small
\setlength{\tabcolsep}{4pt}
\resulttable{
\begin{tabular}{lccccccc}
\hline
Problems & $n$ & $\rho$ & Draft pass & Edit pass & Fixed & Broken & $p$ \\
\hline
MBPP validation & 90 & 0.80 & 33.3 & 30.0 & 1/60 & 4/30 & 0.38 \\
MBPP test & 500 & 0.80 & 34.8 & 28.4 & 6/326 & 38/174 & $<$0.001 \\
MBPP+ test & 221 & 0.80 & 37.6 & 33.0 & 6/138 & 16/83 & 0.052 \\
HumanEval & 164 & 0.79 & 45.7 & 41.5 & 3/89 & 10/75 & 0.092 \\
HumanEval+ & 164 & 0.79 & 39.6 & 36.6 & 3/99 & 8/65 & 0.23 \\
\hline
\end{tabular}
}
\caption{Full SpecRef on code, paired per problem. $\rho$ is the mean share of draft tokens hidden. Pass rates are percentages. Fixed and broken give failing drafts fixed and passing drafts broken. $p$ is the exact McNemar $p$-value. The + rows use EvalPlus tests.}
\label{tab:code-control}
\end{wideevidence}
\begin{wideevidence}{table}
\small
\setlength{\tabcolsep}{4pt}
\resulttable{
\begin{tabular}{lrrrrrrr}
\hline
Policy & Requested & Realized & Touched & HumanEval & HumanEval+ & MBPP & MBPP+ \\
 & share & HE / MBPP & HE / MBPP & 89/75 & 99/65 & 326/174 & 138/83 \\
\hline
Full SpecRef & none & 0.79 / 0.80 & 0.79 / 0.80 & 3/10 & 3/8 & 6/38 & 6/16 \\
SpecRef, tail rule off & none & 0.77 / 0.80 & 0.77 / 0.80 & 4/10 & 4/8 & 5/37 & 6/15 \\
TopK & 0.30 & 0.30 / 0.30 & 0.30 / 0.30 & 3/0 & 2/0 & 4/6 & 3/4 \\
Thresh & 0.30 & 0.29 / 0.31 & 0.29 / 0.31 & 3/0 & 2/0 & 5/5 & 5/3 \\
Graded & 0.30 & 0.30 / 0.30 & 0.30 / 0.30 & 2.67/0 & 2/0 & 3.67/4.33 & 3/3 \\
Soft & 0.30 & 0.29 / 0.31 & 1.00 / 1.00 & 2/23 & 1/20 & 3/51 & 3/19 \\
Random & 0.30 & 0.30 / 0.30 & 0.30 / 0.30 & 0.33/1.33 & 0/1.33 & 2/2.67 & 1.33/1 \\
\hline
\end{tabular}
}
\caption{Complete masking policies on held-out code. F/B counts failing drafts fixed and passing drafts broken out of the denominators in each header. Requested shares come from MBPP validation. Realized shares are test means for HumanEval (HE) and MBPP. Soft reports mean blend strength and the share with positive strength. Graded and Random average three seeds.}
\label{tab:code-masking}
\end{wideevidence}
\begin{wideevidence}{table}
\small
\setlength{\tabcolsep}{4pt}
\resulttable{
\begin{tabular}{lrrrr}
\hline
Policy & HumanEval $\Delta B$ & HumanEval $\Delta A$ & MBPP $\Delta B$ & MBPP $\Delta A$ \\
\hline
SpecRef, tail rule off & 0.0 [0.0, 0.0] & +0.6 [-1.2, +2.4] & -0.6 [-2.3, +1.1] & 0.0 [-0.8, +0.8] \\
TopK & -13.3 [-21.4, -5.3] & +6.1 [+2.4, +9.8] & -18.4 [-24.7, -12.6] & +6.0 [+3.8, +8.4] \\
Thresh & -13.3 [-21.4, -5.3] & +6.1 [+2.4, +9.8] & -19.0 [-24.7, -13.8] & +6.4 [+4.2, +8.8] \\
Graded & -13.3 [-21.4, -5.3] & +5.9 [+2.2, +9.8] & -19.3 [-25.3, -13.8] & +6.3 [+4.0, +8.7] \\
Soft & +17.3 [+4.0, +29.3] & -8.5 [-14.6, -2.4] & +7.5 [-0.6, +15.5] & -3.2 [-6.0, 0.0] \\
Random & -11.6 [-20.0, -3.6] & +3.7 [-0.4, +7.9] & -20.3 [-26.4, -14.8] & +6.3 [+3.9, +8.8] \\
\hline
\end{tabular}
}
\caption{Each complete policy minus full SpecRef on the same drafts. B is the break rate among initially passing programs and A is the pass rate, both in percentage points with paired problem-bootstrap 95\% intervals after averaging seeds per problem. The policies hide different shares, so these are comparisons of whole policies.}
\label{tab:code-masking-paired}
\end{wideevidence}
\begin{wideevidence}{table}
\small
\setlength{\tabcolsep}{4pt}
\resulttable{
\begin{tabular}{lrrrr}
\hline
Policy & HumanEval+ $\Delta B$ & HumanEval+ $\Delta A$ & MBPP+ $\Delta B$ & MBPP+ $\Delta A$ \\
\hline
SpecRef, tail rule off & 0.0 [0.0, 0.0] & +0.6 [-1.2, +2.4] & -1.2 [-3.6, 0.0] & +0.5 [0.0, +1.4] \\
TopK & -12.3 [-20.0, -4.6] & +4.3 [+1.2, +7.9] & -14.5 [-22.9, -7.2] & +4.1 [+0.5, +8.1] \\
Thresh & -12.3 [-20.0, -4.6] & +4.3 [+1.2, +7.9] & -15.7 [-24.1, -8.4] & +5.4 [+1.8, +9.0] \\
Graded & -12.3 [-20.0, -4.6] & +4.3 [+1.2, +7.9] & -15.7 [-23.7, -8.0] & +4.5 [+0.9, +8.3] \\
Soft & +18.5 [+4.6, +32.3] & -8.5 [-14.0, -2.4] & +3.6 [-8.4, +14.5] & -2.7 [-7.7, +1.8] \\
Random & -10.3 [-19.0, -2.6] & +2.2 [-1.6, +6.1] & -18.1 [-26.5, -10.4] & +4.7 [+0.9, +8.7] \\
\hline
\end{tabular}
}
\caption{Differences from full SpecRef on the EvalPlus suites. $\Delta B$ and $\Delta A$ are changes in break rate and pass rate in percentage points with paired problem-bootstrap 95\% intervals.}
\label{tab:code-masking-paired-plus}
\end{wideevidence}
\begin{wideevidence}{table}
\small
\setlength{\tabcolsep}{3pt}
\resulttable{
\begin{tabular}{lrrrrrrrrr}
\hline
Suite & Target & Req. & Real. & Empty & Fixed & Broken & Compiled & $\Delta$B (pp) & Exact \\
 &  & share & share & masks & S/E & S/E & breaks S/E & [95\% CI] & $p$ \\
\hline
MBPP & Full SpecRef & 0.80 & 0.37 & 85 & 8/5 of 326 & 28/9 of 174 & 26/9 & +10.9 [+5.7, +16.7] & $<$0.001 \\
MBPP & Selective TopK & 0.30 & 0.12 & 216 & 2/1 of 326 & 5/2 of 174 & 5/2 & +1.7 [-0.6, +4.6] & 0.38 \\
MBPP+ & Full SpecRef & 0.82 & 0.38 & 36 & 6/4 of 138 & 12/6 of 83 & 11/6 & +7.2 [0.0, +14.5] & 0.11 \\
MBPP+ & Selective TopK & 0.30 & 0.10 & 110 & 1/1 of 138 & 0/2 of 83 & 0/2 & -2.4 [-6.0, 0.0] & 0.5 \\
\hline
\end{tabular}
}
\caption{Statement masks (S) against token-level entropy masks (E) with the same number of hidden tokens on every MBPP draft. The requested share is the size of the full SpecRef or selective TopK mask on the same draft. The realized share is the share the statement masks reached, and each entropy mask hides exactly that many tokens. Empty masks count drafts with no selected statement, which keep their original text and stay in every denominator. Compiled breaks counts broken programs that still compiled. $\Delta B$ is the statement minus entropy break rate with a paired bootstrap 95\% interval, and $p$ is the exact McNemar $p$-value for breaks.}
\label{tab:code-statement}
\end{wideevidence}

\Needspace{15\baselineskip}
\section{Research log}
\label{sec:log}
We replicated SpecRef and tested whether graded and partial masks could reduce breaks. At matched budgets, neither did consistently. With the same token count, SpecRef’s math windows and tail produced more fixes and more breaks than entropy masks. We marked errors by hand. Hiding the first wrong line fixed none of 31 drafts. Including dependent steps fixed 11. Our arithmetic trace missed dependencies written in words, so we tested rewriting from the flagged line to the end.

More labels did little to help the router pinpoint errors. So we judged it by the rewrites it produced, and also asked whether Phi-2's signals could answer an easier question: not which line is wrong, but whether the draft is wrong at all. Skipping the drafts the judge left unflagged had already prevented more breaks than it cost in fixes, so we trained a draft gate to make that call from Phi-2's signals alone. Finally, on MBPP, masking whole statements broke more programs at the larger matched count, although most still compiled. We kept LLaDA and left the proposed hidden-state editor untested.

\section{Implementation}
\newcommand{\guidelines}[3]{%
  \href{https://github.com/VedanthR5/GUIDE/blob/99db297c5011f7ae53ed8a2c36d2f557cb0594ba/#1\##2}{\textcolor{appendixblue}{#3}}%
}
\begin{wideevidence}{table}
\small
\begin{tabular}{@{}ll@{}}
\hline
\textbf{Stage} & \textbf{Implementation and line ranges} \\
\hline
Draft and score transfer & \guidelines{src/guide/draft.py}{L114-L160}{\texttt{draft.py} 114--160}, \guidelines{src/guide/align.py}{L15-L34}{\texttt{align.py} 15--34} \\
Masking and calibration & \guidelines{src/guide/mask.py}{L27-L148}{\texttt{mask.py} 27--148}, \guidelines{src/guide/budgets.py}{L88-L127}{\texttt{budgets.py} 88--127} \\
Refill and evaluation & \guidelines{src/guide/refine.py}{L38-L98}{\texttt{refine.py} 38--98}, \guidelines{src/guide/evaluate.py}{L29-L67}{\texttt{evaluate.py} 29--67} \\
Checker and router & \guidelines{src/guide/checker.py}{L127-L166}{\texttt{checker.py} 127--166}, \guidelines{src/guide/router.py}{L34-L121}{\texttt{router.py} 34--121} \\
GUIDE suffix and statement masks & \guidelines{src/guide/t5_refine.py}{L33-L55}{\texttt{t5\_refine.py} 33--55}, \guidelines{src/guide/code_statement_mask.py}{L67-L116}{\texttt{code\_statement\_mask.py} 67--116} \\
Held-out judge calls and mask plan & \guidelines{scripts/t5_test_confirmation.py}{L276-L343}{\texttt{scripts/t5\_test\_confirmation.py} 276--343} \\
Learned models and cutoffs & \guidelines{t5_gates/fit.py}{L95-L198}{\texttt{t5\_gates/fit.py} 95--198}, \guidelines{t5_gates/fit.py}{L224-L267}{224--267} \\
Router masks and gate evaluation & \guidelines{t5_gates/refill.py}{L67-L110}{\texttt{t5\_gates/refill.py} 67--110}, \guidelines{t5_gates/score.py}{L65-L144}{\texttt{t5\_gates/score.py} 65--144} \\
EvalPlus input matching & \guidelines{src/guide/code_evalplus.py}{L37-L68}{\texttt{code\_evalplus.py} 37--68} \\
EvalPlus evaluator call & \guidelines{scripts/t3_grade_control_plus.py}{L107-L114}{\texttt{scripts/t3\_grade\_control\_plus.py} 107--114} \\
\hline
\end{tabular}
\caption{Project code by stage. Links point to the public code snapshot. Paths are relative to \texttt{src/guide/} unless prefixed with \texttt{scripts/} or \texttt{t5\_gates/}.}
\label{tab:implementation}
\end{wideevidence}

\end{document}